\pdfoutput=1
\documentclass[10pt]{article}
\usepackage[preprint]{tmlr}
\usepackage{amsmath,amsfonts,bm}

\def\eqref#1{equation~\ref{#1}}
\def\1{\bm{1}}

\DeclareMathAlphabet{\mathsfit}{\encodingdefault}{\sfdefault}{m}{sl}
\SetMathAlphabet{\mathsfit}{bold}{\encodingdefault}{\sfdefault}{bx}{n}

\usepackage{xcolor}
\definecolor{darkblue}{rgb}{0,0,0.5}
\usepackage{hyperref}
\hypersetup{colorlinks=true,linkcolor=darkblue,citecolor=darkblue,urlcolor=darkblue,pdftitle={What Does a Training Token Buy? Contextual Information Gain Beyond Perplexity Across Open Model Suites},pdfauthor={Anton Kovalev, Raphael Anaadumba, Nazim A. Belabbaci, Mohammad Arif Ul Alam}}
\usepackage{url}
\usepackage{graphicx}
\usepackage{booktabs}
\usepackage{amsmath,amssymb}
\usepackage{multirow}

\newcommand{\ctx}{s_{\mathrm{ctx}}}
\newcommand{\sref}{s_{\mathrm{ref}}}

\title{What Does a Training Token Buy? Contextual Information Gain Beyond Perplexity Across Open Model Suites}

\author{\name Anton Kovalev \email anton\_kovalev@student.uml.edu \\
      \addr University of Massachusetts Lowell, Lowell, MA, USA
      \AND
      \name Raphael Anaadumba \\
      \addr University of Massachusetts Lowell, Lowell, MA, USA
      \AND
      \name Nazim A.~Belabbaci \\
      \addr Center for Virology and Vaccine Research, Beth Israel Deaconess Medical Center,\\
      Harvard Medical School, Boston, MA, USA
      \AND
      \name Mohammad Arif Ul Alam \\
      \addr North Carolina A\&T State University, Greensboro, NC, USA}

\begin{document}

\maketitle

\begin{abstract}
A held-out loss can fall because a language model uses its context better, or because its expectations before it sees any context improve. A loss curve alone cannot tell the two apart, because the loss sums both contributions. We separate them by scoring each held-out token twice, once given its context and once under the model's own contextual marginal distribution, which is its next-token prediction averaged over reference contexts. The difference between the two surprisals, contextual information gain (CIG), is the pointwise mutual information between context and token under the model. We measure both terms on 790 public checkpoints from seven model families (14M to 12B parameters) and 206 held-out texts, and we judge every trend against each model's own checkpoint-to-checkpoint noise. Three of our results describe training itself. Where the learning rate and the data mixture are documented to be constant, the loss is still falling at $173\times$ the Chinchilla-optimal budget. At matched training tokens, larger models improve faster per doubling on all four model-size ladders, that is, on all four sets of models of different sizes trained on the same data. An additive scaling form, by contrast, predicts no dependence on size. Late in training, only the 70M and 160M Pythia models degrade. Three further results describe the decomposition. Models learn the unconditional term early, since it supplies 40\text{ to }54\% of the fall in loss in the first thousand steps of twelve Pythia runs. Afterwards, against a reference that covers the evaluated vocabulary, it supplies under 3\% in thirteen of fifteen runs. Against a small reference the same term appears to drift, yet this drift is a systematic error of the estimate, which grows in proportion to the share of evaluated tokens that the reference lacks. Finally, articles that predate the training corpus hold a per-token advantage over later articles, and we locate this advantage in the unconditional term. It appears within a thousand steps at every model size, and token counts without any model reproduce it.
\end{abstract}

\section{Introduction}\label{sec:intro}

How long does further training keep improving a language model on text it has not seen, and does the answer depend on the size of the model? Studies of compute allocation answer a neighboring question, namely how to divide a given budget between parameters and data \citep{kaplan2020scaling,hoffmann2022training}. Because these studies fit the final losses of completed runs, they do not follow a single model along its pretraining trajectory. A loss curve from one run does follow the model, yet it leaves a second question open.

A held-out loss can fall for two reasons. The model may use the context of each token better, or it may hold better expectations about the text before it sees any context, and the loss adds the two contributions. We measure them separately. The \emph{context term} is the surprisal of a held-out token given its context, and its average over a text is the usual held-out loss, that is, the held-out cross-entropy in bits. The \emph{unconditional term} is the surprisal of the same token under the model's own prediction without context, which we estimate as the average of its next-token predictions over many reference contexts. We call their difference \emph{contextual information gain} (CIG), because it counts the bits by which the context lowers the surprisal of the token. Formally, CIG is the pointwise mutual information (PMI) between context and token under the model (\S\ref{sec:setup}).

Public checkpoints allow us to ask these questions of training runs that already exist, because seven open model families release their models at many points of training. We score 790 such checkpoints, from models with 14M to 12B parameters, on the same 206 held-out texts. We report every quantity that we compare across families in bits per byte of text, so that models with seven different tokenizers remain comparable.

Nobody designed these runs as experiments. Most of them change the learning rate or the data mixture while they train, so that a loss curve mixes the effect of more training with the effect of the schedule. Wherever the documentation shows that only one factor changes, we treat that stretch of a run, or that group of runs, as a built-in control for one question (\S\ref{sec:setup} and Figure~\ref{fig:coverage} in Appendix~\ref{app:pool}). We judge every trend against the model's own checkpoint-to-checkpoint noise, and we organize the paper around four questions.

\textbf{(1) Does the loss level off if training simply continues?} To answer this question we need a stretch of training in which nothing changes but the number of tokens. Three runs document such a stretch, with a constant learning rate and a constant data mixture. In all three, the held-out loss is still falling when the stretch ends, at $37\times$ to $173\times$ the Chinchilla-optimal budget of about 20 training tokens per parameter (\S\ref{sec:duration}).

\textbf{(2) Does a larger model learn more from the same tokens?} An additive scaling form, read along a training run, answers no, because it predicts that one more doubling of training tokens is worth the same at every model size. We test this prediction on \emph{model-size ladders}, which are sets of models of different sizes trained on the same data, so that we can compare sizes at the same number of training tokens. On four such ladders the gain per doubling rises with model size, and we call this dependence the \emph{size effect}. Because the peak learning rate also changes with size in Pythia, we use two pairs of sizes that share a peak learning rate as a second control. Late in training both pairs show the same sign (\S\ref{sec:additivity}). To our knowledge, this dependence had not been measured directly along public training runs.

\textbf{(3) When does more training hurt, and can a single run tell?} A small upward turn of a loss curve may be noise. We therefore take each run's noise floor from the scatter between its own neighboring checkpoints, so that a decline becomes a resolved statement that needs no second run. Pythia supplies the control, because its models were trained twice with the same sizes, schedule and data order. One set of runs makes 0.9 passes over the standard Pile, and the other makes 1.45 passes over its deduplicated variant. Late in training only the 70M and 160M models get worse, whereas smaller models, which are trained much further beyond their optimal budget, keep improving, and so do larger ones. The second pass over the data costs held-out loss in all ten domains from 70M to 410M parameters, yet it costs nothing measurable from 1B on (\S\ref{sec:band}). The Pythia authors, by contrast, found no evidence of such a cost on benchmarks \citep{biderman2023pythia}.

\textbf{(4) Under what conditions does the decomposition provide information beyond held-out loss?} After warm-up the decomposition adds little, and we count that as a result in its own right. Against a reference that contains the evaluated vocabulary, the unconditional term is flat, with a slope under 3\% of the loss slope in 13 of 15 runs. From there on, CIG therefore rises as fast as the loss falls. The improvements in (1) to (3) are therefore improvements over a fixed unconditional baseline, and they are not shifts in what the models expect before they see context. We learn more from the decomposition than from the loss in two places. The first is the start of training, where the unconditional term supplies $40\text{ to }54\%$ of the fall in loss during the first thousand steps of twelve Pythia runs. A model first learns which tokens are frequent, and the loss alone cannot show where that phase ends. The second is a comparison between two sets of text. Small models reach a lower loss on articles that predate the training corpus than on later articles, which looks like memorization. We find instead that the advantage resides in the unconditional term at every model size, and that token counts without any model reproduce it (\S\ref{sec:vocab}). The decomposition also carries a warning about the instrument itself, because against a small reference the unconditional term appears to drift in proportion to the share of evaluated tokens that the reference lacks (\S\ref{sec:duration}).

In this paper we establish what happens along real training runs, because the question of why it happens can be asked well only once the effects and their conditions are known. We observe these runs and do not steer them, and we therefore tie each statement to the control that supports it. We leave the cause of the size effect and the allocation of compute to experiments that can intervene (\S\ref{sec:limitations}). Put briefly, a training token first buys knowledge of which tokens are frequent, and after that it buys gain from context, more of it in a larger model. We report further observations on the decay phase, on domains and on stopping in \S\ref{sec:further}.

\section{Background and related work}\label{sec:background}
\textbf{The measurement.} The idea of estimating the information content of text from predictive models goes back to \citet{shannon1951prediction}. The mutual information between past and future symbols was later studied under the name of predictive information \citep{bialek2001predictability,crutchfield2003regularities}. In the definition of CIG, the choice that matters is the reference (\S\ref{sec:setup}). A common shortcut takes the model's prediction after a bare beginning-of-sequence (BOS) token as the ``empty context'', but that prediction is not a neutral reference. The first position behaves as an attention sink \citep{xiao2024efficient}, and its next-token distribution at released checkpoints is far from any marginal. We therefore average over reference contexts. A companion methods paper \citep{kovalev2026baseline} studies that failure and the stability of the averaged reference, and we use no result of that paper here. That models learn token frequencies before they learn to use context is known from studies of word acquisition and of the order in which models learn statistics \citep{chang2022word,belrose2024neural}.

\textbf{Scaling laws.} \citet{kaplan2020scaling} fit joint power laws in parameters $N$ and data $D$ with an interaction, whereas \citet{hoffmann2022training} fit the additive form $L = E + A N^{-a} + B D^{-b}$ to the final losses of runs whose learning-rate schedule was matched to their token budget. Replications and reconciliations \citep{besiroglu2024chinchilla,porian2024resolving,pearce2024reconciling} concern the compute-optimal frontier, and recent work asks which component of the cross-entropy scales \citep{yan2025what}. We ask a different question, namely what a further doubling of tokens does for held-out loss along actual training runs. Our question includes regimes that those fits exclude, in particular repeated data \citep{muennighoff2023scaling}, training far beyond the optimal budget \citep{sardana2024beyond,gadre2024language,springer2025overtrained}, and schedule effects \citep{hu2024minicpm,hagele2024scaling}.

\textbf{Checkpoint suites.} Public intermediate checkpoints make training dynamics observable \citep{biderman2023pythia,groeneveld2024olmo,olmo2024two,liu2023llm360,allal2025smollm,smollm3report2025,apertus2025,workshop2022bloom}. Earlier studies of training trajectories follow loss and benchmark curves \citep{xia2023training}, word acquisition \citep{chang2022word}, internal state \citep{kim2025knowledge} or token-level loss for data selection \citep{lin2024rho}. Paloma \citep{magnusson2023paloma} establishes bits per byte as the unit for comparing tokenizers. Our contribution is the decomposition of the loss along these trajectories, whereas the checkpoints themselves are not new.

\section{Measurement setup}\label{sec:setup}

\textbf{The measure.} For a held-out token $x_t$ with context $x_{<t}$, we define contextual information gain as the difference of two surprisals,
\begin{equation}\label{eq:cig}
g(t) \;=\; \sref(t) - \ctx(t) \;=\; \log_2 \frac{p_\theta(x_t \mid x_{<t})}{\bar q(x_t)} \quad [\text{bits}],
\qquad
\bar q(v) \;=\; \frac{1}{N}\sum_{i=1}^{N} p_\theta(v \mid c_i),
\end{equation}
where $\bar q$ is the model's own \emph{unconditional distribution}. It is the model's contextual marginal distribution, which we estimate by averaging its next-token predictions over $N$ reference contexts $c_i$ taken from held-out documents. The \emph{context term} $\ctx$ is the surprisal that the model assigns to the token given its context, and its mean over the probes is the held-out loss. The \emph{unconditional term} $\sref$ is the surprisal of the same token under $\bar q$. With this choice of $\bar q$, the gain $g$ is the pointwise mutual information between context and token under the model, and its expectation is the model's predictive information $I(X_t; X_{<t})$ \citep{bialek2001predictability,crutchfield2003regularities}. CIG is thus the inference-only, autoregressive analog of pointwise $\mathcal{V}$-information \citep{ethayarajh2022understanding}. Because we keep the probe texts fixed, the unconditional term obeys $\mathbb{E}_{P}[-\log_2 \bar q] = H(P) + \mathrm{KL}(P \,\|\, \bar q)$, with $H(P)$ the same at every checkpoint. A change of the term over training is therefore a change of the divergence between the probes' token distribution $P$ and $\bar q$. In practice $\bar q$ is an estimate from a finite reference, and we show in \S\ref{sec:duration} that the quality of this estimate matters.

\textbf{Probes.} We score 206 held-out texts, of which two hundred are stratified by domain. The stratified set comprises six Wikipedia subject areas with 20 articles each (biology, economics, history, philosophy, physics, sociology), 20 PubMed Central articles (biomedicine), 20 Python source files under permissive licenses (software), 20 Project Gutenberg passages (literature) and 20 Federal Register rules (regulation). The other six texts are Wikipedia articles that serve as a fixed anchor: in every scoring session we score one fixed checkpoint again on this anchor, to confirm that the measurement has not moved. From each text we score the first 1{,}800 tokens under the model's own tokenizer, and we score shorter texts whole. The probe set is English-only and frozen, so that every statement about a domain is a statement about these probes. Each probe carries a contamination label that we fixed before we scored any model (150 probes \emph{certain} to be in pre-2020 corpora, 30 verifiably \emph{post-cutoff}, from 2026, and 20 \emph{likely}). We use a second label, for the kind of knowledge a text conveys, only in Appendix~\ref{app:domains}.

\textbf{References.} Because the unconditional distribution $\bar q$ is an average over reference contexts, it requires reference documents. The reference of our first measurements, $\bar q_B$, consists of 12 held-out documents from five kinds of text (21{,}600 contexts, Appendix~\ref{app:refsize}), and we keep a 3-document Wikipedia reference $\bar q_A$ (5{,}400 contexts) as a sensitivity check. For \S\ref{sec:duration} we add a second, larger family of references, which are nested samples of 12, 50, 200 and 800 documents from the validation split of the Pile \citep{gao2020pile}. The 12-document sample of this family is not the 12 documents of $\bar q_B$. We say that a reference \emph{covers} a token if the token occurs in the reference documents at least once, and we call the fraction of evaluated tokens that are not covered the \emph{uncovered share}. Results about the context term involve no reference, whereas every number that we report about the unconditional term names its reference.

\textbf{Models.} The seven families are Pythia (both variants of the Pile, identical data order, 14M to 12B parameters), SmolLM2 (135M, 360M, 1.7B), SmolLM3-3B, OLMo and OLMo2 (1B), Amber-6.7B, Apertus-8B and BLOOM (560M to 3B). Together they provide 27 series of checkpoints with 790 checkpoints, which yields 162{,}740 text-checkpoint evaluations (Table~\ref{tab:pool}, Appendix~\ref{app:pool}). We run all measurements in 32-bit floating point (fp32, TF32 off). One fixed checkpoint, scored on the six anchor texts, reproduces to $\leq 5\times10^{-5}$ bits per token across five scoring runs on three GPU models. In 16-bit bf16, by contrast, the context term was wrong by $+0.76$ bits at 1{,}800-token contexts and did not reproduce from run to run, so we never pool bf16 rows with fp32 rows (Appendix~\ref{app:precision}). Because Pythia-12B was first scored in bf16, we scored its 17 checkpoints again in fp32, and we use those scores throughout.

\textbf{Unit.} We report quantities that we compare across families in bits per byte (bpb). This unit is the surprisal of the scored tokens of a probe, in bits, divided by the number of UTF-8 bytes of the scored text (Appendix~\ref{app:precision}). It is the only scale that is comparable across tokenizers with vocabularies of 32k to 250k \citep{magnusson2023paloma}. Statements that compare groups of tokens within one tokenizer are in bits per token, and we say so wherever we make them.

\textbf{Terms.} A \emph{model-size ladder}, or \emph{ladder} for short, is a set of models of different sizes trained on the same data. The \emph{training multiple} $D/20N$ is the number of training tokens $D$ of a model with $N$ parameters, divided by 20 tokens per parameter. The compute-optimal budgets of \citet{hoffmann2022training} are close to that ratio (their Table~3), and we call it the Chinchilla-optimal budget. A \emph{doubling} is a factor of two in training tokens, that is, one unit on a $\log_2$ axis, and it never denotes a repeated pass over the data unless we say so. The \emph{gain} is the decrease of held-out loss per doubling, $-\,d\,\ctx/d\log_2 D$, in bpb per doubling. A model's \emph{noise floor} is its own checkpoint-to-checkpoint scatter, which we compute as the robust (MAD) standard deviation of the second differences of its probe-mean loss curve, divided by $\sqrt{6}$. We call a slope \emph{resolved} when its bootstrap interval excludes zero and its magnitude exceeds the floor.

\textbf{Estimators.} We estimate a local gain as a least-squares slope over at least 4 checkpoints that span at least 0.8 doublings. To every slope we attach a 95\% interval from a two-level bootstrap that resamples probes and checkpoints. The size effect of \S\ref{sec:additivity} is a regression across models and has no floor of its own, so we call it resolved on its interval alone. BLOOM's curves have 6 or 7 points and give no usable floor, so we test its slopes on their intervals only and label them accordingly.

\textbf{Constant windows.} A statement about how long the loss keeps falling requires a stretch of a run in which nothing changes but the number of tokens. Several runs follow a schedule in three phases, namely a \emph{warm-up} in which the learning rate rises, a \emph{stable phase} in which it is constant, and a \emph{decay phase} in which it falls. The stretch that we need has a constant learning rate, which in such a schedule is the stable phase, and a constant, documented data mixture. Three models have such a \emph{constant window}: SmolLM2-1.7B stage 1 and SmolLM3-3B stage 1, according to their reports, and Apertus-8B stage 1. The Apertus window ends at 7{,}038\,B tokens, where its batch size doubles and, by its report, its first data stage ends \citep{apertus2025}. SmolLM2-135M and 360M have constant-learning-rate windows whose mixture we could not verify, so we show these two windows but do not count them as evidence. Runs with a cosine schedule have no such window, and we use them only for comparisons between models at the same token counts.

\section{Held-out loss keeps falling at constant learning rate and data}\label{sec:duration}

\begin{table}[t]
\caption{We list every constant-learning-rate window. We report the gain as the decrease of held-out loss in bpb per doubling of training tokens, with a 95\% interval from a bootstrap over probes and checkpoints. The first three rows are the constant windows (64 checkpoints in all, $13+22+29$). In the last two columns we give the slope of the unconditional term as a percentage of the loss fall, against the 12 documents of $\bar q_B$ and against 800 documents. The number in parentheses is the uncovered share of the evaluated tokens. A dash marks a quantity that we did not measure. In the window column, T stands for $10^{12}$ training tokens.}
\label{tab:clean}
\begin{center}\scriptsize
\setlength{\tabcolsep}{2pt}
\begin{tabular}{@{}llcrlcc@{}}
\toprule
 & window, & & & & \multicolumn{2}{c}{unconditional term, slope\,/\,loss fall (uncovered)} \\
model & training tokens & $n$\,/\,dbl. & $\times$Chin & gain [95\% CI] & 12 documents ($\bar q_B$) & 800 documents \\ \midrule
Apertus-8B & stage 1, $\leq$7.04T & 13/4.84 & 37$\times$ & $\mathbf{+0.0145}\;[0.0103,0.0181]$ & 26.0\% (27.5\%) & 2.2\% (2.0\%) \\
SmolLM2-1.7B & stage 1 (web) & 22/4.46 & 173$\times$ & $\mathbf{+0.0108}\;[0.0083,0.0125]$ & 17.2\% (26.6\%) & 0.6\% (1.9\%) \\
SmolLM3-3B & stage 1 & 29/6.43 & 132$\times$ & $\mathbf{+0.0095}\;[0.0077,0.0112]$ & 22.7\% (28.7\%) & 2.8\% (2.1\%) \\
\midrule
\quad Apertus-8B & $\leq$8T & 14/5.19 & 48$\times$ & $\mathbf{+0.0155}\;[0.0108,0.0188]$ & 27.0\% & -- \\
SmolLM2-360M & mix.\ unverified & 12/3.58 & 414$\times$ & $\mathbf{+0.0067}\;[0.0041,0.0078]$ & 25.8\% & -- \\
SmolLM2-135M & mix.\ unverified & 6/2.58 & 556$\times$ & $\mathbf{+0.0059}\;[0.0041,0.0065]$ & 15.1\% & -- \\
\bottomrule
\end{tabular}
\end{center}
\end{table}

Three runs have a documented window in which the learning rate and the data mixture stay constant (\S\ref{sec:setup}), and in all three the held-out loss is still falling when the window ends (Table~\ref{tab:clean}). The gain is positive and resolved in each window, at $0.009\text{ to }0.015$ bpb per doubling of training tokens, and none of the three runs is slowing down into its noise floor. Over its window the loss falls by $0.05\text{ to }0.07$ bpb in total, at $5\text{ to }11$ noise floors per doubling, and it is still falling at $173\times$ the Chinchilla-optimal budget. That loss keeps falling far beyond the optimal budget is known from models trained to different budgets, each a separate run with its own schedule \citep{sardana2024beyond,gadre2024language}, whereas we measure the fall inside single runs. The two windows with an unverified mixture agree with this picture, out to $556\times$. Because all three models are larger than the 70M and 160M models of \S\ref{sec:band}, our statement holds for these windows and for models of this size. Three shorter windows in the middle of training, each about a quarter of a doubling long, do not yield a resolved gain (Appendix~\ref{app:slopes}).

\begin{figure}[t]
\centering
\includegraphics[width=\textwidth]{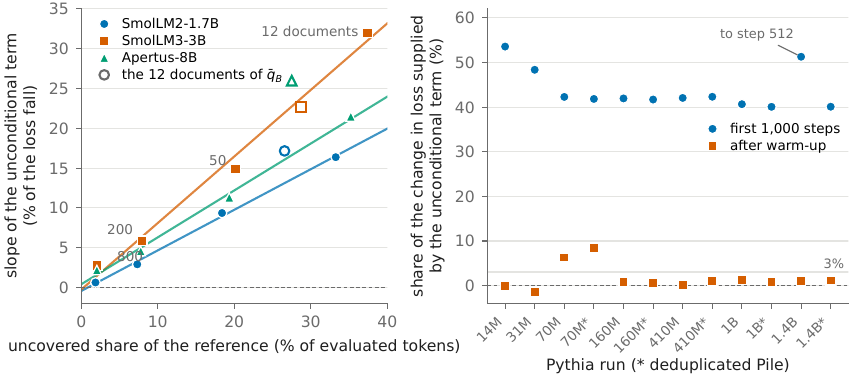}
\caption{The unconditional term across training. \emph{Left.} We plot its slope in the three constant windows, as a percentage of the loss fall, against the uncovered share of the reference. Filled markers are the nested references of 12, 50, 200 and 800 documents, and open markers are the 12 documents of $\bar q_B$. The apparent drift is proportional to the uncovered share and vanishes with it. \emph{Right.} We show its share of the change in loss in twelve Pythia runs, during the first thousand steps and afterwards, measured against 800 documents.}
\label{fig:refsize}
\end{figure}

\textbf{After warm-up the unconditional term is flat, provided that the reference covers the vocabulary.} We measured the unconditional term in the same three windows against nested references of 12, 50, 200 and 800 held-out documents (Figure~\ref{fig:refsize}, left). The 800 documents contain all but $1.9\text{ to }2.1\%$ of the evaluated tokens, and against them the slope of the term is 0.6\%, 2.8\% and 2.2\% of the loss slope for SmolLM2-1.7B, SmolLM3-3B and Apertus-8B. The same measurement gives under 3\% in ten of twelve Pythia runs, and the two exceptions are the 70M runs, with 8.5\% and 6.3\% (Appendix~\ref{app:refsize}). The unconditional term is therefore flat in 13 of 15 runs. In these runs the improvement in loss is an improvement over a fixed unconditional baseline, and CIG rises as fast as the loss falls, to within $0.6\text{ to }2.8\%$ in the three windows. We attribute a gain to context only in this measured sense.

\textbf{Against a small reference the term appears to drift, and this drift is a systematic error of the estimate, not a change in the model.} Against the 12 documents of $\bar q_B$ the unconditional term rises by $17\text{ to }26\%$ of the loss fall in the three windows, and against the nested 12-document reference it rises by $16\text{ to }32\%$. The rise reproduces and follows a law, yet the model is not its cause. It arises because we estimate $\bar q$ from too few documents, and it is proportional to the uncovered share. A straight line through the four nested references fits with $r^2$ of $0.989\text{ to }0.998$, and its intercept at zero uncovered share lies within $\pm0.4\%$ of the loss slope. The mechanism is simple: a token that never occurs in the reference receives, in $\bar q$, only the probability that the model leaks to it in contexts where it does not occur. As predictions sharpen during training, the leak shrinks and the surprisal of that token under $\bar q$ grows. In $\bar q_B$ such tokens make up $27\text{ to }29\%$ of the evaluated tokens and carry $106\text{ to }108\%$ of the rise, whereas the tokens that the reference does contain move slightly the other way. The rise therefore belongs to the estimate of $\bar q$ and not to the model's unconditional expectations. A split by token frequency against the 800 documents shows the same pattern. The tokens that the reference lacks still rise in all three windows, whereas no group of tokens that occurs more than three times has a resolved slope (Table~\ref{tab:bins}). From this result we derive a rule for the measurement, which we follow throughout. We report the uncovered share with every number about the unconditional term, and we use a reference that covers at least 98\% of the evaluated tokens.

\begin{table}[!ht]
\caption{The slope of the unconditional term against the 800-document reference in the three constant windows, which we split by how often a token occurs in the reference. The column ``share'' is the share of the evaluated tokens in the group. The slope is the contribution of the group as a percentage of the loss fall, where a positive value means that the term rises while the loss falls. An asterisk marks a value whose 95\% interval excludes zero.}
\label{tab:bins}
\begin{center}\footnotesize
\begin{tabular}{@{}lrrrrrr@{}}
\toprule
 & \multicolumn{2}{c}{SmolLM2-1.7B} & \multicolumn{2}{c}{SmolLM3-3B} & \multicolumn{2}{c}{Apertus-8B} \\
occurrences in the reference & share & slope & share & slope & share & slope \\ \midrule
absent & 1.9\% & $+0.9\%$$^{*}$ & 2.1\% & $+1.6\%$$^{*}$ & 2.0\% & $+1.1\%$$^{*}$ \\
1 to 3 & 4.4\% & $+0.5\%$$^{*}$ & 4.6\% & $+0.5\%$ & 4.5\% & $+0.6\%$ \\
4 to 30 & 14.6\% & $+0.2\%$ & 16.1\% & $+0.1\%$ & 15.5\% & $+0.1\%$ \\
31 to 300 & 25.1\% & $-0.2\%$ & 27.7\% & $-0.2\%$ & 26.4\% & $+0.2\%$ \\
more than 300 & 54.0\% & $-0.8\%$ & 49.5\% & $+0.7\%$ & 51.6\% & $+0.2\%$ \\
\midrule
all tokens & 100\% & $+0.6\%$ & 100\% & $+2.8\%$$^{*}$ & 100\% & $+2.2\%$$^{*}$ \\
\bottomrule
\end{tabular}
\end{center}
\end{table}

\textbf{In the first thousand steps, token frequencies supply $40\text{ to }54\%$ of the loss fall, and then that source is exhausted.} During warm-up the unconditional term is not flat. Between the untrained model and step 1000 it supplies $40\text{ to }54\%$ of the fall in loss in twelve Pythia runs, measured against 800 documents (Figure~\ref{fig:refsize}, right). The share is nearly the same from 70M to 1.4B parameters, at 40 to 42\%, and it is larger in the two smallest models (Table~\ref{tab:warmup} in Appendix~\ref{app:terms}). Part of this share is the first step from a uniform guess to the frequencies of the tokens. After warm-up the source is exhausted, because over the later checkpoints the term moves by under 3\% of the loss slope in ten of the twelve runs, as it does in the constant windows. A second measurement also points to an early end. The gap between older and newer articles in the unconditional term (\S\ref{sec:vocab}) already has $92\text{ to }114\%$ of its final size at step 1000. What a model expects before it sees any context is therefore settled early, and whatever the model learns afterwards, it learns over that fixed baseline. That models learn token frequencies before they learn to use context is known \citep{chang2022word,belrose2024neural}. What we add is the size of that contribution and the observation that it ends with warm-up. The loss alone cannot show this change, because it is the sum of the two terms. Inside the warm-up we have four checkpoints per run, which are too few to determine the step at which the change occurs (Appendix~\ref{app:terms}).

\section{At matched training tokens, larger models improve faster}\label{sec:additivity}

The additive form $L(N, D) = E + A N^{-a} + B D^{-b}$ \citep{hoffmann2022training} was fitted to the final losses of runs whose learning-rate schedule was matched to their token budget. We do not refit this form, and we make no statement about the compute-optimal frontier. Instead, we test one implication of the form when it is read along a training run. At the same number of training tokens $D$, the gain per doubling of $D$ should not depend on the size $N$, that is, $\partial^2 L / \partial \log_2 N\, \partial \log_2 D = 0$. Forms with an interaction between $N$ and $D$ permit such a dependence \citep{kaplan2020scaling,videau2026skaling,xu2026data}. It is known that a larger model reaches a given loss with fewer training tokens \citep{kaplan2020scaling}. That is a statement about the level of the loss, which the additive form reproduces, whereas our question concerns the slope. Intermediate checkpoints allow a direct test on held-out text. For a model-size ladder we regress the gain of every size on $\log_2 N$, and the slope $\beta$ of this regression, in bpb per doubling of tokens per doubling of parameters, is the size effect. Under the additive form it is zero. We compute it in two ways. First, we compute it once per ladder over the whole evaluated range, with an interval from a bootstrap that resamples probes and checkpoints (the same checkpoints for every size where the sizes share a checkpoint grid). This estimate uses the checkpoints past a \emph{warm-up guard}, which excludes the earliest part of training (Appendix~\ref{app:additivity}). Second, we compute it locally, at each token count $D$ shared by the ladder, from the local gains.

\begin{table}[t]
\caption{The size effect $\beta$ on the four ladders, in bpb per doubling of tokens per doubling of parameters. Whole range means one regression per ladder over all matched checkpoints past the warm-up guard, with a 95\% interval from a bootstrap over probes and checkpoints. In the local columns we give the $n$ comparisons at single token counts, all positive and resolved, with their median, the number of distinct windows behind them (windows), and the largest number of windows that share no checkpoint (disjoint). $^{\dagger}$The ladder is interpolated, and seven of its eight local windows begin before the warm-up guard (see text). $^{\ddagger}$The deduplicated ladder with Pythia-12B added, scored in fp32.}
\label{tab:ladders}
\begin{center}\small
\setlength{\tabcolsep}{2.8pt}
\begin{tabular}{@{}lllrrrr@{}}
\toprule
 & & whole range & \multicolumn{4}{c}{local comparisons} \\
ladder & sizes & $\beta$ [95\% CI] & $n$ & median $\beta$ & windows & disjoint \\ \midrule
Pythia, deduplicated & 7 (70M to 6.9B) & $\mathbf{+0.0061}\;[0.0055, 0.0072]$ & 13 & $+0.0078$ & 9 & 2 \\
Pythia, standard & 6 (14M to 1B) & $\mathbf{+0.0020}\;[0.0018, 0.0022]$ & 31 & $+0.0018$ & 25 & 4 \\
SmolLM2, stable phase & 3 (135M to 1.7B) & $\mathbf{+0.0022}\;[0.0016, 0.0027]$ & 6 & $+0.0022$ & 4 & 1 \\
BLOOM, ROOTS$^{\dagger}$ & 4 (560M to 3B) & $\mathbf{+0.0069}\;[0.0052, 0.0094]$ & 8 & $+0.0324$ & 4 & 1 \\
\midrule
all four & & & 58 & & 42 & 8 \\
\midrule
Pythia, dedupl., with 12B$^{\ddagger}$ & 8 (70M to 12B) & -- & 13 & $+0.0073$ & 9 & -- \\
\bottomrule
\end{tabular}
\end{center}
\end{table}

\begin{figure}[t]
\centering
\includegraphics[width=0.82\textwidth]{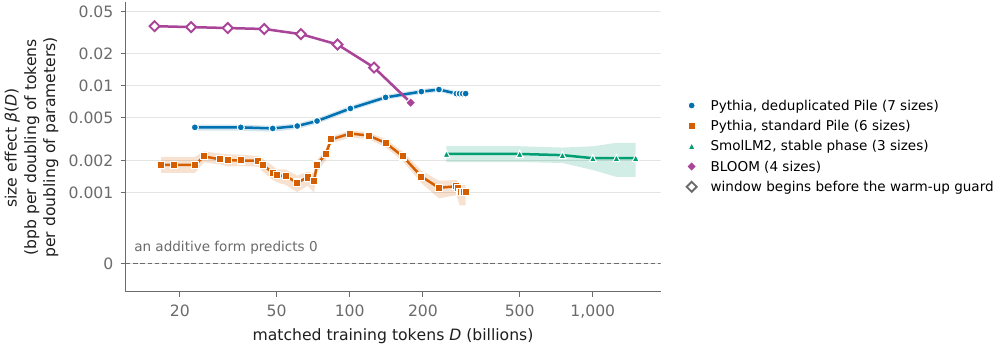}
\caption{The local size effect $\beta(D)$ at matched training tokens $D$, with bootstrap bands, on the four ladders (symmetric-log axis). An additive form predicts zero (dashed). Neighboring points share checkpoints, and in Table~\ref{tab:ladders} we give the number of windows that do not. Open markers show comparisons whose window begins before the warm-up guard.}
\label{fig:additivity}
\end{figure}

\textbf{Every doubling of training tokens buys a larger model more.} Over the whole evaluated range, $\beta$ is positive on every ladder, with an interval that excludes zero (Table~\ref{tab:ladders}). Ordered from the largest effect to the smallest, the ladders are BLOOM, the deduplicated Pile, SmolLM2 and the standard Pile. Locally, $\beta(D)$ is positive and resolved at all 58 matched token counts (Figure~\ref{fig:additivity}). Because neighboring comparisons share checkpoints, these are not 58 independent tests, and at most 8 of their 42 distinct windows share no checkpoint with one another (Table~\ref{tab:ladders}). All 8 of these disjoint comparisons are positive and resolved. When we add Pythia-12B in fp32, the deduplicated ladder stays positive and resolved at all 13 token counts.

We attach three qualifications to this result. \emph{First}, on the standard Pythia ladder the trend is not an ordering, because over the range the 70M and 160M models gain less per doubling than the 14M and 31M models. These are the two sizes of \S\ref{sec:band}. From 70M upward the gain rises at every step in size, on the standard Pile up to 1B and on the deduplicated Pile up to 6.9B. On the other two ladders it rises at every step as well, and we list the gain of every model in Appendix~\ref{app:windows}. \emph{Second}, BLOOM supports the direction and nothing more. It has three or four checkpoints per model in the evaluated range, seven of its eight local windows begin before the warm-up guard, and its whole-range value is 0.21 of the median of its local values. In addition, its ladder is interpolated and its token accounting is unverified. \emph{Third}, the two Pythia ladders of Table~\ref{tab:ladders} differ by a factor of 3.0 only because they cover different sizes. On the four sizes that both corpora have, and on the same checkpoints, the size effect is only slightly larger on the deduplicated Pile (Table~\ref{tab:shared} in Appendix~\ref{app:windows}).

\begin{table}[t]
\caption{Two pairs of sizes with equal peak learning rate. In each cell we give the token counts at which the pair is resolved positive and resolved negative, out of all matched token counts, and the median of $\beta_{\mathrm{pair}}$ in bpb per doubling of tokens per doubling of parameters. Positive means that the larger model gains more per doubling. The guard excludes the warm-up (Appendix~\ref{app:additivity}).}
\label{tab:pairs}
\begin{center}\footnotesize
\setlength{\tabcolsep}{3pt}
\begin{tabular}{@{}lccc@{}}
\toprule
pair & all checkpoints ($\geq$1.07\,B) & past the guard ($\geq$15.7\,B) & past 100\,B \\ \midrule
410M/1B, deduped & 19/12 of 38, med.\ $+0.0008$ & 19/5 of 31 & 13/0 of 13, med.\ $+0.0101$ \\
410M/1B, standard & 26/11 of 38, med.\ $+0.0017$ & 26/4 of 31 & 13/0 of 13, med.\ $+0.0041$ \\
6.9B/12B, both fp32 & 12/0 of 16, med.\ $+0.0038$ & 13/0 of 13, med.\ $+0.0054$ & 8/0 of 8, med.\ $+0.0097$ \\
\bottomrule
\end{tabular}
\end{center}
\end{table}

\textbf{Two pairs of sizes with an equal peak learning rate show the same sign.} The peak learning rate falls with size across the Pythia suite, so a positive $\beta$ could be an effect of the learning rate. To separate the two, we examine two pairs of neighboring sizes that share a peak learning rate, the data order and the corpus (Table~\ref{tab:pairs}). For Pythia-6.9B and 12B, the Pythia paper and the released configuration files agree on the rate. In this pair the larger model gains more per doubling at 13 of 13 matched token counts from 23\,B tokens on (9 distinct windows). For Pythia-410M and 1B the two sources disagree, because Table~1 of the Pythia paper gives both models the same peak rate, whereas the released configuration gives 1B a rate 1.2 times smaller (Appendix~\ref{app:additivity}). Past 100\,B tokens the larger model of this pair gains more at 13 of 13 matched token counts on both corpora (9 distinct windows each). The margin is $7.9$ and $3.7$ noise floors late in training, and it is $1.2$ and $3.7$ times the median of the corresponding ladder over the same range. If the size effect came from the learning rate, the pair would be weaker than its ladder and not stronger. The two pairs thus corroborate the ladders, although they do not replace them.

\textbf{The advantage of the larger model is not present from the start.} Just after the warm-up guard, the smaller model of the 410M and 1B pair gains \emph{more} per doubling, resolved at $16.8\text{ to }29.4$\,B tokens on the deduplicated corpus and at $16.8\text{ to }25.2$\,B on the standard one. From 73\,B and 31\,B on, every matched token count is resolved in the other direction. Because the additive form predicts no size effect at any budget, it fails here in both directions. The coupled forms that we know of give the effect one sign at every budget. They do so either through a single interaction term between size and data or through a power of the sum of a size term and a data term. A change of sign requires a data exponent that depends on size, with the smaller model gaining faster early and saturating sooner. We state this as a hypothesis without a fit, since we cannot yet explain the reversal and cannot exclude the learning rate as its cause in this early window. The 6.9B and 12B pair has a coarser grid there, and its first local window, at 23 to 61\,B tokens, is positive.

\section{Only the 70M and 160M models get worse late in training}\label{sec:band}

Pythia's runs on the deduplicated and the standard Pile share sizes, schedule and data order, so they form a controlled comparison of size and corpus. The deduplicated runs make 1.45 passes over their data, whereas the standard runs make 0.9 passes. In Figure~\ref{fig:dedup} we show the gain late in training, and we give the corresponding tables in Appendix~\ref{app:band}.

\textbf{Two sizes reverse.} The 160M model gets worse on both corpora ($-0.0157$ bpb per doubling on the standard Pile and $-0.0224$ on the deduplicated one), whereas the 70M model gets worse on the deduplicated corpus only ($-0.0105$ against $+0.0041$). Every smaller model, at $484\times$ to $1071\times$ the Chinchilla-optimal budget, and every larger model is still improving. In particular, the 14M model improves at $1071\times$ while the 160M model gets worse at $93\times$. On this measurement, late degradation is therefore not a threshold in tokens per parameter. It is confined to these two sizes and is strongest at 160M, where it appears on both corpora. A late rise of in-domain loss has been reported for Pythia models up to 410M and related to their hidden dimension \citep{godey2024small} and to the convergence of their layers \citep{diehlmartinez2024tending}. On held-out text we find a narrower decline, which at 70M appears only with the second pass.

\begin{figure}[t]
\centering
\includegraphics[width=0.46\textwidth]{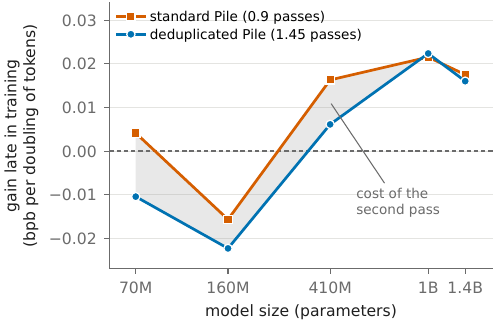}
\caption{Gain late in training against model size, for five Pythia sizes on both variants of the Pile, which share the data order. The late window is the last ${\approx}0.9$ doublings (tokens $\geq 0.55\times$ the final count). The shaded difference between the deduplicated run (1.45 passes over its data) and the standard run (0.9 passes) is the cost of the second pass. This cost is within one noise floor of zero from 1B on.}
\label{fig:dedup}
\end{figure}

\textbf{A second pass over the data costs held-out loss up to 410M, and nothing measurable from 1B.} We define the corpus effect as the late gain of the deduplicated run minus the late gain of the standard run. It is $-0.0146$ at 70M, $-0.0067$ at 160M and $-0.0102$ at 410M ($8.8$, $3.3$ and $4.9$ noise floors). At 1B and 1.4B, by contrast, the effect is $+0.0008$ ($0.6$ floors) and $-0.0015$ ($0.9$ floors), both unresolved, as we had predicted before the comparison. Where the effect exists, it is negative in 10 of 10 domains at every size (29 of 30 cells resolved). It is largest in code at 160M and 410M, which can be a signature of content as much as of repetition, but the cost does not rest on code (Appendix~\ref{app:band}). A few passes over the data are reported to change the loss little \citep{muennighoff2023scaling}, and the Pythia authors found no evidence on benchmarks that the second pass hurt \citep{biderman2023pythia}. With held-out loss we detect its cost at three model sizes and in all ten domains, at up to $8.8$ noise floors.

\section{The advantage of older articles is a difference in token frequencies}\label{sec:vocab}

The probe set contains a contrast in which the genre is held fixed, and on this contrast the decomposition corrects a tempting reading of the loss. The set includes ten PubMed Central articles from 2019 or earlier, which are in the Pile \citep{gao2020pile}, and ten articles from 2026, which no Pile-trained model has seen. At the final checkpoint of the 14M to 70M Pythia models, the loss is lower on the older articles by $0.39\text{ to }0.48$ bits per token, which looks like memorization. In the 1.4B to 6.9B models the gap is no longer resolved ($0.03\text{ to }0.09$), which looks as if the two sets were alike. Neither reading is complete (Table~\ref{tab:seen}). The unconditional term favors the older articles by $0.56\text{ to }0.61$ bits per token at every model size (fourteen runs, each resolved), and at step 1000 the gap already has $92\text{ to }114\%$ of its final size. Token counts of held-out documents, with no model at all, give the same gap of $0.66$ $[0.38, 0.94]$ bits per token. The older articles therefore use vocabulary that is more frequent in text of this kind. That such a gap can come from the texts themselves is known from work on membership inference, where tests that never query the model reproduce it \citep{duan2024membership,das2024blind}. With the decomposition we can locate the shift inside the model. The gap in the unconditional term persists while the loss gap closes with model size (by $0.059\;[0.038, 0.079]$ bits per token per doubling of parameters). What the models gain from context must therefore be larger on the newer articles, and indeed CIG is larger there by $0.51\text{ to }0.56$ bits per token at 1.4B to 6.9B, resolved in three of the four runs of these sizes. The larger models thus recover from context what the newer vocabulary costs them. Two limits apply to this result, because the contrast compares only ten articles against ten, and per byte the loss gap is not resolved at any single size (Appendix~\ref{app:terms}).

\begin{table}[t]
\caption{Newer articles minus older articles at the final checkpoint, in bits per token, for one Pythia run per size (the run on the deduplicated Pile where it exists). A positive value in the first two rows is a higher surprisal on the newer articles, and a positive value in the third row is a larger gain from context on them. An asterisk marks a value whose 95\% interval excludes zero. We give all fourteen runs in Appendix~\ref{app:band}.}
\label{tab:seen}
\begin{center}\footnotesize
\setlength{\tabcolsep}{4pt}
\begin{tabular}{@{}lrrrrrrrrr@{}}
\toprule
 & 14M & 31M & 70M & 160M & 410M & 1B & 1.4B & 2.8B & 6.9B \\ \midrule
loss & $+0.48$$^{*}$ & $+0.48$$^{*}$ & $+0.39$$^{*}$ & $+0.29$$^{*}$ & $+0.18$ & $+0.11$ & $+0.09$ & $+0.05$ & $+0.03$ \\
unconditional term & $+0.56$$^{*}$ & $+0.58$$^{*}$ & $+0.58$$^{*}$ & $+0.59$$^{*}$ & $+0.60$$^{*}$ & $+0.60$$^{*}$ & $+0.61$$^{*}$ & $+0.61$$^{*}$ & $+0.60$$^{*}$ \\
CIG & $+0.08$ & $+0.10$ & $+0.19$ & $+0.31$ & $+0.42$ & $+0.49$ & $+0.52$$^{*}$ & $+0.55$$^{*}$ & $+0.56$$^{*}$ \\
\bottomrule
\end{tabular}
\end{center}
\end{table}

\section{Further observations on the decay phase, domains, and stopping}\label{sec:further}

We report three further observations briefly, and we give their measurements in Appendices~\ref{app:harvest} to \ref{app:stopping}.

\textbf{While the learning rate decays, the loss falls faster per doubling.} Four runs have a decay phase, in which the learning rate falls from its stable value (\S\ref{sec:setup}). We divide the gain in the decay phase by the same model's gain early in the stable phase, and we call this ratio the \emph{harvest factor}. The loss falls about 17 times faster per doubling in three of the runs and 36 times faster in SmolLM3-3B (Table~\ref{tab:harvest}). The level of the factor is confounded, because in every run with a documented curriculum the decay begins together with a new data stage \citep{allal2025smollm,smollm3report2025,apertus2025}. The shape inside SmolLM3's decay is not confounded in this way, because its mixture is constant there. Its factor more than triples from the first half of the decay to the second, which is the direction reported for loss \citep{hu2024minicpm,hagele2024scaling} (Figure~\ref{fig:harvest}).

\textbf{The ranking of domains by gain is stable in the plateau window but not late in training.} We define the plateau window of the learning curve as steps 11{,}000 to 38{,}000 of the 143{,}000 training steps. On the deduplicated Pythia ladder, all ten domains gain at every size during this window, in nearly the same order across a $99\times$ span of parameters (Kendall $W = 0.82$). Late in training the agreement is weak ($W = 0.34$, Appendix~\ref{app:domains}). A contrast between kinds of text, which we had specified in advance, shows no resolved difference.

\textbf{A model's own noise floor yields a stopping diagnostic that needs no second run.} We call a run \emph{improving} if its gain at the end exceeds two floors, \emph{degrading} if the gain lies below minus two floors, and \emph{at floor} in between, and we have not tuned this convention. Across 22 series the diagnostic classifies 18 as improving, 2 as degrading (the 70M and 160M runs on the deduplicated Pile) and 2 as at floor (both BLOOM, whose floors are unusable). The three models of \S\ref{sec:duration} are still improving at the end of their constant windows, as we had predicted in advance (Table~\ref{tab:stopping} in Appendix~\ref{app:stopping}). We offer this criterion as a diagnostic and not as a stopping rule.

\section{Limitations}\label{sec:limitations}

\textbf{We observe public training runs and did not control them.} The peak learning rate falls with size across the Pythia suite. The two Pythia pairs with an equal peak rate mitigate this confound (\S\ref{sec:additivity}), although for one of them, 410M and 1B, the published sources disagree on the rate. We could not verify the data mixtures of SmolLM2-135M and 360M, so their constant-learning-rate windows support no claim in \S\ref{sec:duration}. In SmolLM2-1.7B, SmolLM3-3B and Apertus-8B, the decay of the learning rate begins together with a new data stage, so we cannot separate the two effects (\S\ref{sec:further}). One series that we scored, Pythia-2.8B on the standard Pile, serves other weights on its intermediate branches, and we exclude it. An audit of weight fingerprints found two more such cases (Appendix~\ref{app:pool}).

\textbf{The estimators have stated limits.} Decay windows are 0.11 to 0.32 doublings long with 4 to 13 checkpoints, and the statistics of their shape rest on a per-checkpoint noise that we measured in stable windows. Counts of comparisons are not counts of independent tests, and in \S\ref{sec:additivity} we give the number of windows that share no checkpoint. The size effect $\beta$ is a regression across models, and on one ladder it summarizes a relation that is not monotone.

\textbf{The unconditional term depends on its reference.} A reference that lacks part of the evaluated vocabulary makes the term drift (\S\ref{sec:duration}). Our 800-document reference comes from the validation split of the Pile, which is the training distribution of the Pythia models but not of the other families. In the two 70M Pythia runs, a remainder of 5.2\% and 7.3\% of the loss slope resides in tokens that the reference does cover, and we report this remainder without being able to explain it.

\textbf{Scope.} The probes are 206 fixed English texts. The context term does not tell us how far back the useful context reaches, and the analysis with shortened contexts in Appendix~\ref{app:range} is exploratory. The contrast between older and newer articles compares ten articles against ten and exists only for Pile-trained models. We have no explanation yet for the early reversal of the size effect or for the excess of SmolLM3's harvest factor.

\section{Conclusion}

Contextual information gain splits a held-out loss into a context term and an unconditional term, because we score each token both under its context and under the model's own context-free prediction. In public training runs, models learn the unconditional term within the first thousand steps, and the term is flat afterwards, provided that the reference contains the evaluated vocabulary. A reference that does not contain it produces an apparent drift in proportion to what it lacks. Later improvements of held-out loss are therefore improvements over a fixed unconditional baseline. Where the learning rate and the data are constant, the loss keeps falling to $173\times$ the Chinchilla-optimal budget. At matched training tokens, larger models improve faster on four model-size ladders, which an additive form read along a training run does not predict. Only the 70M and 160M models get worse late in training. Finally, an advantage of older text that the loss alone would read as memorization in small models, and as absent in large ones, is a constant difference in token frequencies that larger models make up from context. The cause of the size effect, and of its early reversal, remains open.

\subsubsection*{Broader Impact Statement}
We evaluate public models on published text that we use under its licenses, the work involved no human subjects, personal data or annotation labor, and we foresee no direct path from a measurement method to misuse.

\subsubsection*{Code and Data}
We will release our code, the probe set, the per-checkpoint results and the dated list of our predictions as supplementary material when this paper is published, and every model that we evaluate is a public download. We wrote down and dated our predictions before the analyses that test them, and the supplementary material will list every prediction with its verdict, including those that failed.

\subsubsection*{Use of AI Assistants}
AI assistants (Claude by Anthropic and Gemini by Google) supported the experiment design, coding, analysis and interpretation of results, reference checking, drafting and editing of this work, and the authors bear full responsibility for its content.

\bibliography{refs}
\bibliographystyle{tmlr}

\appendix
\clearpage
\section{Pool, provenance, and exclusions}\label{app:pool}
\begin{figure}[h]
\centering
\includegraphics[width=\textwidth]{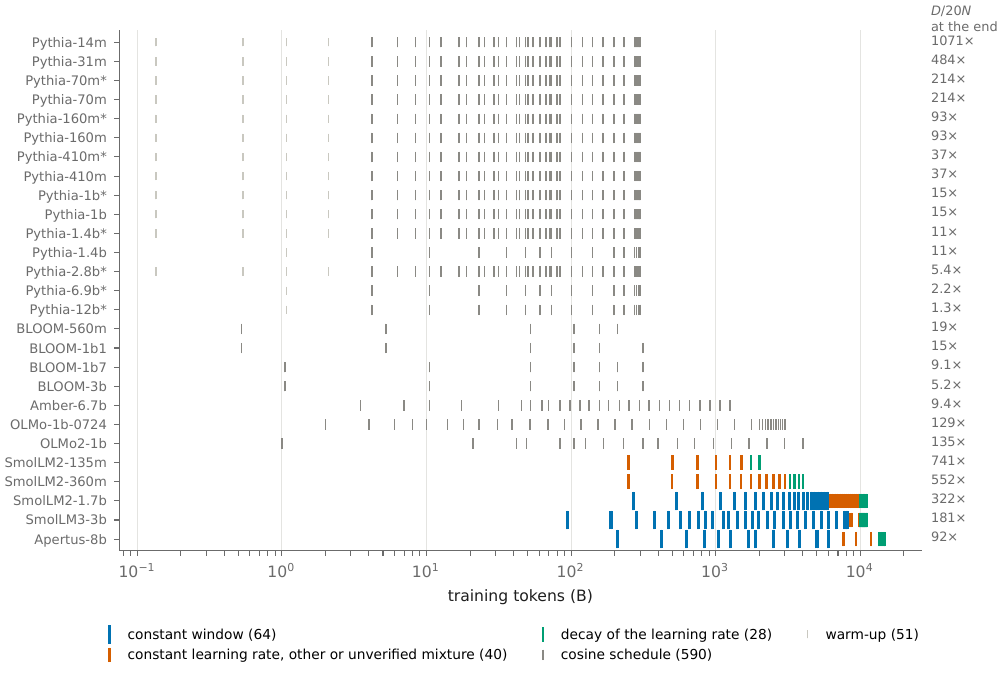}
\caption{The checkpoints of the 27 series, which we place in training regimes from documented boundaries only. The legend gives the number of checkpoints in each regime. The constant windows hold 13 checkpoints of Apertus, 22 of SmolLM2-1.7B and 29 of SmolLM3. We do not draw the 17 checkpoints at step 0. In the right margin we give the training multiple $D/20N$ at the last checkpoint of each series, and a star marks the deduplicated Pile. We exclude Pythia-2.8B on the standard Pile, because its public intermediate branches serve other weights.}
\label{fig:coverage}
\end{figure}

\begin{table}[h]
\caption{The pool. The column ``max.\ mult.'' gives the largest training multiple of any checkpoint, which is the number of training tokens $D$ divided by $20N$. WSD is a schedule with a warm-up, a stable phase and a decay. In the last column we list the verified facts about each training regime that define the analysis windows.}
\label{tab:pool}
\begin{center}
\scriptsize
\setlength{\tabcolsep}{3pt}
\resizebox{\textwidth}{!}{%
\begin{tabular}{@{}lllll@{}}
\toprule
family & sizes (checkpoints) & schedule & max.\ mult. & verified facts about the regime \\
\midrule
Pythia, deduplicated Pile & 70M to 6.9B (41/41/41/41/41/41/17) & cosine & $214\times$ & peak learning rates as in the Pythia paper, \\
\quad and 12B (17) & \emph{1.45 passes over the data} & & & identical batch size and data order \\
Pythia, standard Pile & 14M to 1.4B (41$\times$6, 17) & cosine & $1071\times$ & 14M and 31M are not part of the suite \\
 & \emph{2.8B excluded (below)} & & & \\
SmolLM2 & 135M (8), 360M (16), 1.7B (41) & WSD & $741\times$ & stages of 1.7B verified, \\
 & & & & mixtures of 135M and 360M unverified \\
SmolLM3 & 3B (47) & WSD & $181\times$ & 13 checkpoints in the decay (stage 3) \\
OLMo and OLMo2 & 1B-0724 (38), 1B (20) & cosine & $135\times$ & the grid of OLMo2 has a gap of 4.4 doublings \\
Amber (LLM360) & 6.7B (31 of 360) & cosine & $9\times$ & 1.26T tokens \\
Apertus & 8B (20) & WSD & $92\times$ & batch doubles at 7{,}038\,B, stages at 7T, 12T, 13.5T, \\
 & & & & cooldown from 13.35T, 1-sqrt to $0.1\times$ the peak \\
BLOOM & 560M, 1.1B, 1.7B, 3B (6/6/7/7) & cosine & $19\times$ & multilingual (about 30\% English), \\
 & & & & tokens per step unverified \\
\bottomrule
\end{tabular}
}
\end{center}
\end{table}

The seven families give 27 series of checkpoints, each a model at one numerical precision, with 790 checkpoints and 162{,}740 text-checkpoint evaluations. We count OLMo and OLMo2 as one family, and we exclude two bf16 series. The bf16 series of Pythia-160M on the deduplicated Pile has a single checkpoint, and its two scoring passes disagreed by 0.1425 bits, whereas the bf16 series of Pythia-410M on the deduplicated Pile served only to calibrate the precision. Pythia-12B is one of the 27 series. It was first scored in bf16, and we then scored all 17 of its checkpoints again in fp32 (Appendix~\ref{app:additivity}). Every table and figure shows its fp32 scores, and the series takes no part in the calibration of the noise floor.

\textbf{Why we exclude Pythia-2.8B on the standard Pile.} In the Hugging Face repository \texttt{EleutherAI/pythia-2.8b}, the intermediate branches that we evaluated are of two kinds. The early branches carry a copy of the weight file of the final checkpoint. This file is \texttt{model.safetensors}, which \texttt{transformers} loads by default, and its SHA-256 is identical on \texttt{main} and on the six early branches that we checked. The later branches carry weights whose scores nearly coincide with those of Pythia-2.8B on the deduplicated Pile. At all seven checkpoints from 140\,B tokens, the mean over the probes agrees to within $1.6\times10^{-4}$ bits per byte, which is $0.09$ of the noise floor of that model. The problem is also reported publicly on the model page.\footnote{\url{https://huggingface.co/EleutherAI/pythia-2.8b/discussions/5}} Anyone who loaded intermediate checkpoints of this repository through \texttt{transformers} with the default choice of file therefore received the final model on the early branches. The exclusion removes a standard ladder of eight sizes, one cell of the corpus effect and one row of the contrast between older and newer articles from an earlier stage of our analysis. No result of this paper depends on it.

\textbf{An audit of weight fingerprints.} We compared the scores of the checkpoints within every series, and we say that two checkpoints have the same fingerprint if their context terms agree to within $10^{-4}$ bits per token on every probe. The audit found the signature of the early Pythia-2.8B branches twice more. The branch \texttt{step26000} of Pythia-1.4B on the deduplicated Pile has the scores of its final checkpoint, step 143000, and it is one checkpoint of 41. We report its effect on every analysis in Appendices~\ref{app:precision} and \ref{app:stopping}, and a second scoring on a GPU confirmed that the released branch gives these scores. One checkpoint of BLOOM-1.7B duplicates another, and we have not yet traced the cause. Before the audit we had recorded the prediction that it would flag only Pythia-2.8B (prediction 25 in the supplementary material), and the audit refutes that prediction.

\textbf{Verified facts about the training regimes.} We take the peak learning rates of the Pythia models from Table~1 of the Pythia paper, where they range from $10^{-3}$ to $1.2\times10^{-4}$ and each decays to $0.1\times$ its peak \citep{biderman2023pythia}. For the 1B model the released configuration file gives another value (Appendix~\ref{app:additivity}). We take the stages of SmolLM2-1.7B from its report \citep{allal2025smollm}. They are web data from 0 to 6T tokens, two further stages from 6T to 8T and from 8T to 10T, and from 10T to 11T a decay with a new mixture, in which the learning rate falls linearly to zero over the last 10\% of the steps. The stages of SmolLM3 come from its report and its branch names \citep{smollm3report2025}. Stage 3, from 10T to 11.1T, is the decay, which is linear to zero over the final 10\% and has one mixture throughout. The facts about Apertus come from its launch script and its report \citep{apertus2025}. The script gives a peak learning rate of $1.1\times10^{-4}$, a minimum of $1.1\times10^{-5}$ and a 1-sqrt cooldown over 403{,}905{,}806 samples, which corresponds to 1{,}654\,B tokens with an onset at 13{,}346\,B. The batch grows from 1024 to 2048 sequences after 1{,}718{,}272{,}000 samples, which corresponds to 7{,}038\,B tokens and agrees with the step count of the final checkpoint. The report gives a first data stage to 7T, a further change at 12T, and a cooldown that coincides with a change to the sources of highest quality at 13.5T. The text of the report gives 8T for the change of the batch size, although its own step count contradicts that value. The names of BLOOM's revisions give token counts, but its tokens per step are unverified.

\section{Estimators, floors, and precision}\label{app:precision}
\textbf{Unit.} For each probe we add the surprisal of the scored tokens, in bits, and divide by the number of UTF-8 bytes of the scored text. The scored text is the first 1{,}800 tokens, or the whole text if it is shorter, and the source-code probes are short and scored whole. At an earlier stage of this work we divided by the bytes of the whole stored text. That normalization understates the levels and slopes of the prose probes by a factor of $1.56\text{ to }1.81$, depending on the tokenizer. The 58 comparisons behind the size effect are positive and resolved in both units. In the supplementary material we give every numerical output of the analysis in both units, and we list the results whose status differs between them.

\textbf{Local gain.} The local gain at a checkpoint is the least-squares slope of the probe-mean context term on $\log_2$ of the training tokens, with its sign reversed. We take it over the smallest symmetric window around the checkpoint that has at least 4 checkpoints and spans at least 0.8 doublings, and in a decay phase we take the slope over the whole phase. In every test of the size effect the local windows start at 15.7\,B tokens or later. This guard keeps them clear of the bend of the learning-rate schedule at 3\,B tokens, where the warm-up ends and the cosine decay begins.

\textbf{Noise floor.} The floor of a model is $1.4826 \cdot \mathrm{median}\,|\Delta^2 y - \mathrm{median}\,\Delta^2 y| / \sqrt{6}$, where $y$ is the probe-mean curve of the context term over the checkpoints of the model and $\Delta^2 y$ is its second difference.

\textbf{Bootstrap.} We report 95\% percentile intervals of a bootstrap on two levels, which resamples probes and resamples checkpoints. For the harvest factors we use a paired bootstrap over probes.

\textbf{Shape of the harvest factor.} A factor between two neighboring checkpoints divides a difference of levels by a very small step in $\log_2$ tokens, so it is dominated by noise. A block factor over a quarter or a half of a decay depends only on the two checkpoints at its ends, and its error bar follows from the noise per checkpoint.

\textbf{Calibration of the noise.} For independent noise per checkpoint, the second differences have $\sqrt{6}$ times its standard deviation, so the floor is already an estimate of the scatter per checkpoint. We also measured that scatter directly, as the residual about a quadratic fit inside each smooth window. It is $0.51$, $1.20$ and $0.58$ floors in the three constant windows (SmolLM2-1.7B, SmolLM3, Apertus), $1.47$ floors in SmolLM3's decay, and $0.19\text{ to }0.69$ floors in Pythia's plateau windows. The pooled median over the stable windows is $0.45$ floors, and we had recorded in advance the prediction that it would be at most $1.6$ (prediction 22 in the supplementary material). Neighboring checkpoints show no sign of correlated noise. On the pooled median the floor is therefore $2.2$ times the scatter per checkpoint. An error analysis of the decay phase that assumes $\sqrt{6}$ floors per checkpoint, as our first analysis did, overstates the scatter by a factor of $2\text{ to }5$ in the three constant windows.

\textbf{One checkpoint of Pythia-1.4B.} The one exception is the plateau window of Pythia-1.4B on the deduplicated Pile, at $9.5$ floors, and it is the effect of a single checkpoint. The branch \texttt{step26000} lies $34$ floors below the fit through its neighbors, and it is lower than its neighbors on every probe. A second scoring on a GPU with the reference runner returned the stored scores of all 206 probes without any difference, for this checkpoint and for a control checkpoint of the same run. The test allowed $5\times10^{-4}$ bits per token, so the cause lies in the released weights and not in our measurement. The audit of Appendix~\ref{app:pool} shows that the scores of this branch are identical to those of the final checkpoint, which is the same repository failure that led us to exclude Pythia-2.8B, confined here to one checkpoint. Removing the checkpoint changes no $\beta$ of the deduplicated ladder at any of the 13 token counts. It moves Kendall's $W$ of the plateau window by less than $0.001$, and it leaves the late window of \S\ref{sec:band} untouched. It removes only the $D^{*}_{\mathrm{read}}$ that the checkpoint had created (Appendix~\ref{app:stopping}). The pooled median above includes this window.

\textbf{Acceleration inside a decay.} For the acceleration statistics of \S\ref{sec:further} we use the measured scatter of each model, and we account for the checkpoint that the two halves of a decay share. Neglecting the shared checkpoint, as our first error analysis did, overstates the significance by a factor of about $1.2$. On this basis the second half exceeds the first by $4.6\sigma$, $8.2\sigma$ and $11.4\sigma$ in SmolLM2-360M, SmolLM2-1.7B and SmolLM3. In Apertus the second half is the lower one, by $1.0\sigma$, and on its capped window Apertus excludes an acceleration of SmolLM3's size at $8.8\sigma$. With one floor per checkpoint the four values are $2.7\sigma$, $4.2\sigma$, $13.7\sigma$ and $0.6\sigma$, and the exclusion is at $5.2\sigma$, whereas with $\sqrt{6}$ floors per checkpoint they are $1.1\sigma$, $1.7\sigma$, $5.6\sigma$ and $0.3\sigma$, and the exclusion is at $2.1\sigma$.

\textbf{Floors on uneven grids.} The floor takes second differences by checkpoint index, so that on a grid that is not uniform in $\log_2$ tokens a part of a real trend enters the floor. A variant that uses divided differences on the $\log_2$ axis removes this contribution. It is $0.83$ times our floor for Apertus, $0.93\text{ to }1.16$ times for the three SmolLM models with a stable window, and $0.27\text{ to }0.79$ times on Pythia's grid. For Apertus and Pythia our floor is therefore the larger of the two, and verdicts that rest on it are conservative, while for the SmolLM models the two floors agree to within $16\%$.

\textbf{Precision.} At the anchor checkpoint, bf16 changed the context term over contexts of 1{,}800 tokens by $+0.76$ bits while the unconditional term stayed inside its band. Damage of this kind depends on the position in the context, so an evaluation that reads only short contexts does not detect it. Two bf16 passes over the same checkpoint disagreed by 0.1425 bits. For Pythia-410M the slopes in bf16 and in fp32 differed by less than the floor of that model (0.0075 against 0.0208 bits per token), whereas for Pythia-12B the two precisions do not agree. Its probe-mean context term differs between bf16 and fp32 by up to $0.077$ bits per token, and its comparison with the 6.9B model changed sign when we scored it in fp32 (Appendix~\ref{app:additivity}). We therefore pool no bf16 rows with fp32 rows. We compute the statistics of the size effect, the corpus effect and the domains from fp32 rows only, and every table and figure shows fp32 scores.

\section{Slopes in every regime}\label{app:slopes}
\begin{figure}[h]
\centering
\includegraphics[width=\textwidth]{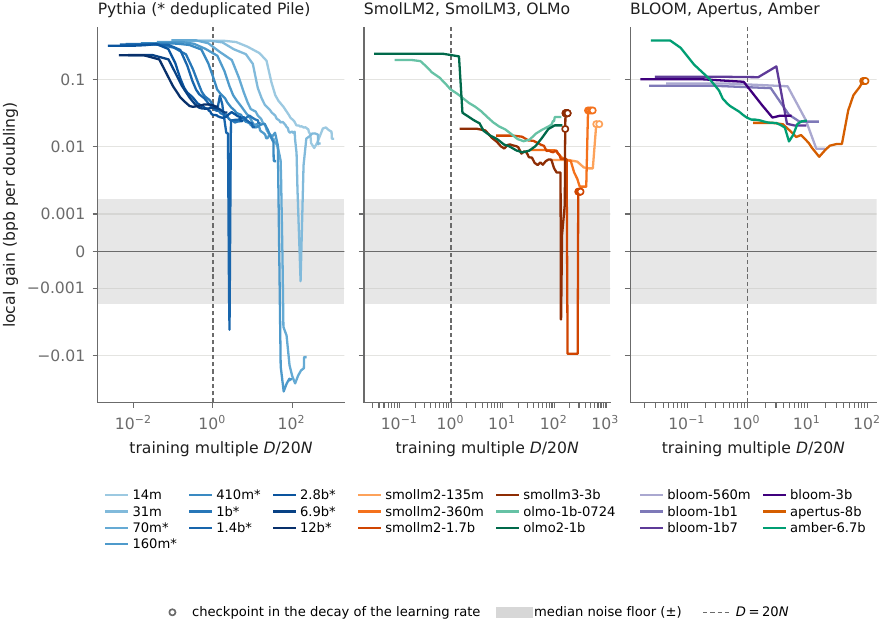}
\caption{Local gain per doubling against the training multiple $D/20N$ for every checkpoint, by family (logarithmic axes, linear near zero). A universal curve would collapse the lines, and they do not collapse. In schedules with warm-up, stable phase and decay, we fit local gains inside each checkpoint's own regime. Where a regime is too short for the estimator, we use the window of the whole curve (every decay phase, SmolLM3's stage 2, and Apertus's stable checkpoints after the cap). Of the Pythia runs on the standard Pile we draw only 14M and 31M. The sharp dip of the Pythia-1.4B curve near $D/20N = 2.6$ is an effect of one checkpoint of that run that carries the final weights (Appendix~\ref{app:pool}).}
\label{fig:chin}
\end{figure}

In the supplementary material we provide the full table of slopes per regime as machine-readable output. It lists every model and every phase (warm-up, stable, cosine, decay), with the slope of the context term and of the unconditional term against both small references, their intervals, and whether each slope is resolved. In Figure~\ref{fig:chin} we show the local gain of every checkpoint against the training multiple.

\textbf{Constant-learning-rate windows that are not resolved.} Three short windows in the middle of training lie outside the constant windows of \S\ref{sec:setup}. For SmolLM2-1.7B the gain is $+0.0060$ $[-0.0073, +0.0282]$ bpb per doubling in stage 2 and $-0.0264$ $[-0.0592, +0.0049]$ in stage 3, and for SmolLM3 it is $-0.0036$ $[-0.0547, +0.0134]$ in stage 2. Each window has 5 to 7 checkpoints over about a quarter of a doubling, which is too short for the estimator.

\textbf{The unconditional term against the small references.} The table gives the slope of the unconditional term against the references of 3 and of 12 documents. We show in Appendix~\ref{app:refsize} that this slope is proportional to the share of evaluated tokens that the reference lacks. It therefore describes the reference and not the models, and we draw no conclusion from it.

\section{Robustness checks of the size effect}\label{app:additivity}
\textbf{The standard ladder with 1.4B.} With Pythia-2.8B excluded and 1.4B added, the standard ladder has seven sizes (14M to 1.4B) on 13 matched token counts. The local size effect is resolved positive at 13 of 13, with median $+0.0022$, as we had predicted (prediction 24).

\textbf{Counting parameters without embeddings.} The Pythia authors recommend this count. Under it, the median of the local size effect is $+0.0064$ on the deduplicated ladder (13 of 13 resolved positive) and $+0.0011$ on the standard ladder (31 of 31), and no resolved comparison changes sign.

\textbf{The two corpora.} In Appendix~\ref{app:windows} we compare them on the four sizes that they share.

\textbf{Pairs of sizes with equal peak learning rate.} At every matched token count we form $\beta_{\mathrm{pair}} = (g_{\mathrm{large}} - g_{\mathrm{small}})/\log_2(N_{\mathrm{large}}/N_{\mathrm{small}})$ from the local gains of the two models, with a paired bootstrap over probes. In Table~\ref{tab:pairs} we give the number of token counts at which the pair is resolved positive and resolved negative, and the median.
For the 410M and 1B pair, Table~1 of the Pythia paper gives a peak learning rate of $3\times10^{-4}$ for both models, whereas the configuration file released for the 1B model gives $2.5\times10^{-4}$. We could not determine which value was used in training, so this pair controls the learning rate only if the paper's table is right. For the 6.9B and 12B pair the paper and the configuration files agree, at $1.2\times10^{-4}$.

We recorded two predictions about the first pair before we computed it. Prediction 13 required a majority of resolved positive token counts on both corpora, over all matched checkpoints. The data did not confirm it, because the deduplicated pair is positive at 19 of 38. The evaluation as coded started at 1.07\,B tokens and omitted the warm-up guard that every other test of the size effect applies (15.7\,B). With the guard, which is a correction that we made after the fact, both pairs have a majority (19 of 31 and 26 of 31, with medians $+0.0015$ and $+0.0023$). Prediction 14 required the pair's median to be within three times the ladder's. We could neither confirm nor refute it, because the test as recorded compared medians over two different token ranges. Past 100\,B tokens both pairs are resolved positive at 13 of 13 token counts, from 9 distinct local windows each. This is the scope of the statement in \S\ref{sec:additivity}, and we fixed it before we ran the control. Just after the guard the sign is reversed, with a first local value of $-0.0013$ on the deduplicated corpus and $-0.0027$ on the standard one, per doubling of parameters.

The 12B checkpoints were first scored in bf16, and in those rows the 6.9B and 12B pair was negative and within one noise floor. Scored again in fp32, the pair is resolved positive at 13 of 13 token counts past the guard. Without the guard it is resolved positive at 12 of 16 token counts and nowhere resolved negative.

\section{Late gains, the second pass, and older against newer articles}\label{app:band}
\textbf{Late gains and the corpus effect.} Values are in bpb per doubling, and the late window comprises the tokens $\geq 0.55\times$ the final count. In the last column we divide the corpus effect by the noise floor of the deduplicated run.
\begin{center}\small \begin{tabular}{@{}lrrrr@{}}
\toprule
$N$ & standard (0.9 ep) & deduped (1.45 ep) & corpus effect & $\div$ dedup floor \\ \midrule
70M & $+0.0041$ & $-0.0105$ & $-0.0146$ & 8.81 \\
162M & $-0.0157$ & $-0.0224$ & $-0.0067$ & 3.29 \\
410M & $+0.0163$ & $+0.0061$ & $-0.0102$ & 4.94 \\
1000M & $+0.0216$ & $+0.0224$ & $+0.0008$ & 0.59 \\
1400M & $+0.0176$ & $+0.0160$ & $-0.0015$ & 0.88 \\
\bottomrule
\end{tabular} \end{center}
\textbf{The corpus effect by domain.} Values are in bpb per doubling, with the standard error of a paired bootstrap over probes in parentheses, and an asterisk marks a value whose 95\% interval excludes zero.
\begin{center}\footnotesize \setlength{\tabcolsep}{4pt}
\begin{tabular}{@{}lrrr@{}}
\toprule
domain & \multicolumn{1}{c}{70M} & \multicolumn{1}{c}{160M} & \multicolumn{1}{c}{410M} \\ \midrule
biology & $-0.0160\,(0.0019)$$^{*}$ & $-0.0087\,(0.0033)$$^{*}$ & $-0.0123\,(0.0012)$$^{*}$ \\
biomedicine & $-0.0134\,(0.0017)$$^{*}$ & $-0.0035\,(0.0014)$$^{*}$ & $-0.0068\,(0.0009)$$^{*}$ \\
economics & $-0.0153\,(0.0017)$$^{*}$ & $-0.0070\,(0.0012)$$^{*}$ & $-0.0101\,(0.0012)$$^{*}$ \\
government-regulation & $-0.0199\,(0.0026)$$^{*}$ & $-0.0045\,(0.0023)$$^{*}$ & $-0.0111\,(0.0013)$$^{*}$ \\
history & $-0.0142\,(0.0018)$$^{*}$ & $-0.0088\,(0.0022)$$^{*}$ & $-0.0112\,(0.0016)$$^{*}$ \\
literature-classics & $-0.0147\,(0.0020)$$^{*}$ & $-0.0053\,(0.0016)$$^{*}$ & $-0.0085\,(0.0019)$$^{*}$ \\
philosophy & $-0.0139\,(0.0018)$$^{*}$ & $-0.0076\,(0.0028)$$^{*}$ & $-0.0082\,(0.0010)$$^{*}$ \\
physics & $-0.0128\,(0.0021)$$^{*}$ & $-0.0063\,(0.0025)$$^{*}$ & $-0.0092\,(0.0012)$$^{*}$ \\
sociology & $-0.0082\,(0.0015)$$^{*}$ & $-0.0043\,(0.0011)$$^{*}$ & $-0.0090\,(0.0009)$$^{*}$ \\
software & $-0.0167\,(0.0027)$$^{*}$ & $-0.0119\,(0.0076)$ & $-0.0162\,(0.0033)$$^{*}$ \\
\bottomrule
\end{tabular} \end{center}
The effect is negative in 10 of 10 domains at each size. It is largest in code at 160M and 410M ($1.9$ and $1.8$ times the median of the other nine domains) and second largest at 70M. Our verdict rests on a permutation test over domain labels, which we had fixed in advance. In a calibration it gave 8.3\% false alarms where Cochran's $Q$ gave 13.3\%. It detects structure at 410M ($p = 0.0055$) but not at 70M ($p = 0.026$) or 160M ($p = 0.78$), against a Bonferroni threshold of $0.0167$ for three sizes. As a supplementary description, which is anti-conservative, $Q$ is $24.0$, $9.9$ and $23.1$ on 9 degrees of freedom at 70M, 160M and 410M, and the excess of code over the median domain has $z$ of $-1.1$, $-0.8$ and $-2.1$. Under the whole-text normalization of Appendix~\ref{app:precision} the test also detects structure at 70M, but this outcome does not survive the correction of the unit. The correction raises the values of the other nine domains relative to code, whose probes are scored whole.

\textbf{Older against newer articles, by term.} Values are the newer articles minus the older ones, in bits per token, at the final checkpoint. A positive value in the first two columns means a higher surprisal on the newer articles, and a positive value in the third means that the models gain more from context on them. An asterisk marks a value whose 95\% interval excludes zero. The table has fourteen Pythia runs, of which Table~\ref{tab:seen} shows one run per size, and it excludes Pythia-2.8B on the standard Pile.
\begin{center}\small \begin{tabular}{@{}lrrr@{}}
\toprule
model & loss & unconditional term & CIG \\ \midrule
Pythia-14m & $+0.483$$^{*}$ & $+0.562$$^{*}$ & $+0.079$ \\
Pythia-31m & $+0.480$$^{*}$ & $+0.576$$^{*}$ & $+0.096$ \\
Pythia-70m & $+0.385$$^{*}$ & $+0.600$$^{*}$ & $+0.214$ \\
Pythia-70m-deduped & $+0.390$$^{*}$ & $+0.581$$^{*}$ & $+0.191$ \\
Pythia-160m & $+0.265$$^{*}$ & $+0.590$$^{*}$ & $+0.325$ \\
Pythia-160m-deduped & $+0.286$$^{*}$ & $+0.593$$^{*}$ & $+0.307$ \\
Pythia-410m & $+0.173$ & $+0.584$$^{*}$ & $+0.411$ \\
Pythia-410m-deduped & $+0.183$ & $+0.602$$^{*}$ & $+0.419$ \\
Pythia-1b & $+0.124$ & $+0.608$$^{*}$ & $+0.484$ \\
Pythia-1b-deduped & $+0.113$ & $+0.599$$^{*}$ & $+0.486$ \\
Pythia-1.4b & $+0.086$ & $+0.598$$^{*}$ & $+0.512$ \\
Pythia-1.4b-deduped & $+0.091$ & $+0.606$$^{*}$ & $+0.515$$^{*}$ \\
Pythia-2.8b-deduped & $+0.052$ & $+0.606$$^{*}$ & $+0.554$$^{*}$ \\
Pythia-6.9b-deduped & $+0.034$ & $+0.598$$^{*}$ & $+0.564$$^{*}$ \\
\bottomrule
\end{tabular} \end{center}
The gap in the loss is resolved in the six smallest runs, whereas the gap in the unconditional term is resolved in all fourteen. The gap in CIG is resolved in three of the four largest.

\section{Measurements of the decay phase behind \S\ref{sec:further}}\label{app:harvest}
\begin{table}[h]
\caption{The harvest factor is the gain in the decay phase divided by the same model's gain early in the stable phase. Each gain is a least-squares slope over its whole window, and the intervals come from a paired bootstrap over probes. The column for the decay covered gives the part $f$ of the model's own learning-rate decay that its checkpoints span. The acceleration is the factor in the second half of the decay minus the factor in the first half, in units of its checkpoint noise $\sigma$. We measure the noise per checkpoint in each model's own stable window, and we account for the checkpoint that the two halves share (in Appendix~\ref{app:precision} we give other conventions). $^{\ast}$Apertus with its stable window capped at 7{,}038\,B tokens (\S\ref{sec:setup}). With the uncapped window its factor is $15.87$ $[12.33, 19.35]$.}
\label{tab:harvest}
\begin{center}\scriptsize
\setlength{\tabcolsep}{4pt}
\begin{tabular}{@{}lrllll@{}}
\toprule
model & decay ckpts & factor [95\% CI] & decay covered & data switch at onset & accel.\ ($\sigma$, calibrated) \\ \midrule
SmolLM2-360M & 4 & $16.84\times$ $[16.0,\,17.9]$ & $f=0.07$ to $1.00$ & unverified & $4.6\sigma$ \\
SmolLM2-1.7B & 4 & $15.22\times$ $[11.6,\,18.9]$ & $f=0.28$ to $1.00$ & yes (stage 4) & $8.2\sigma$ \\
Apertus-8B$^{\ast}$ & 4 & $16.95\times$ $[13.2,\,20.9]$ & $f=0.12$ to $0.88$ & yes (stage 5) & $1.0\sigma$ \\
SmolLM3-3B & 13 & $36.05\times$ $[34.0,\,38.4]$ & $f=0.01$ to $1.00$ & yes (stage 3) & $11.4\sigma$ \\
\midrule
three sparse, pooled & & $16.74\times$ $[15.83,\,17.66]$ & \multicolumn{3}{l}{inverse-variance pooling, $Q=0.72$, $p=0.70$, $I^2=0$} \\
\bottomrule
\end{tabular}
\end{center}
\end{table}

\begin{figure}[h]
\centering
\includegraphics[width=0.60\textwidth]{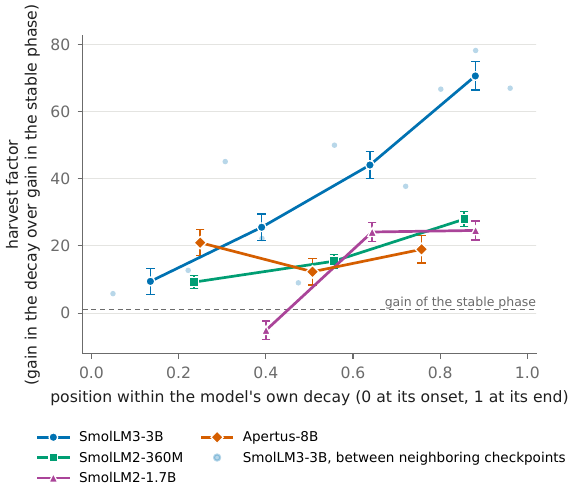}
\caption{The harvest factor against the position within each model's own decay. Points are block factors over quarters of the decay, which we compute from their two endpoint checkpoints, with bars of one $\sigma$ from each model's measured scatter per checkpoint (Appendix~\ref{app:precision}). Apertus uses its capped stable gain. Faint dots are SmolLM3's values between neighboring checkpoints, which are dominated by noise. The dashed line is the gain of the stable phase. For the models with four checkpoints the blocks are the segments. Three curves rise into the anneal, whereas Apertus, the one schedule that stops at a floor of the learning rate, does not.}
\label{fig:harvest}
\end{figure}

\textbf{Learning rates at the end of training.} We document these rates without offering them as an explanation. SmolLM3 and SmolLM2-1.7B decay linearly to zero over the final 10\% of their steps, and SmolLM2-360M decays linearly to zero over the final 20\%, by its released configuration. Apertus follows a 1-sqrt schedule to $0.1\times$ its peak over the final 11\%. SmolLM3 and the two SmolLM2 models thus share the form and the depth of their schedules, yet SmolLM3's factor is $2.2$ times the mean of the two SmolLM2 factors. The learning rate at the end therefore cannot explain SmolLM3's excess. We had written down the hypothesis that it does before we checked the schedules, and we record it as falsified (prediction 21 in the supplementary material).

\textbf{Coverage.} The checkpoints of the other three runs cover their decays more sparsely than the 13 checkpoints of SmolLM3. We therefore resampled SmolLM3's decay at the fractional window and the number of checkpoints of each of the three. Sampled like SmolLM2-360M its factor is $39.2$ $[36.5, 42.3]$, like SmolLM2-1.7B $43.7$ $[40.4, 47.1]$, and like Apertus $35.3$ $[32.2, 38.6]$. Two of the three values lie farther from the sparse runs than SmolLM3's full factor, and the third lies slightly closer. The median share of the gap that coverage closes is $-17\%$, so sparse coverage does not explain the difference.

\textbf{The definition of the window.} The decay of SmolLM2-1.7B can be started where its learning rate begins to fall (9{,}900\,B tokens, 5 checkpoints) or where its mixture changes (10{,}000\,B, 4 checkpoints). The first choice gives a factor of $11.0$ $[7.6, 14.3]$ and the second gives $15.2$. One checkpoint thus moves the factor by $28\%$, so every factor has to be read together with its window. The intervals of the factors resample probes, whereas the table of slopes resamples the checkpoints as well. There the slope of this decay, with 4 checkpoints over $0.11$ doublings, is $-0.165$ $[-0.311, +0.047]$ bpb per doubling. Its interval includes zero in bits per byte of the scored text, although it excludes zero by a small margin under the whole-text normalization of Appendix~\ref{app:precision}.

\textbf{Factors in the two halves of a decay.} The errors are one $\sigma$ from the measured scatter of each model, with the shared checkpoint accounted for. SmolLM3 goes from $17.4$ in the first half to $57.3$ in the second, a difference of $+39.9 \pm 3.5$. SmolLM2-1.7B goes from $-5.1$ to $24.4$ ($+29.5 \pm 3.6$). SmolLM2-360M goes from $9.2$ to $21.5$ ($+12.3 \pm 2.7$). Apertus, on its capped stable gain, goes from $21.0$ to $15.6$ ($-5.4 \pm 5.1$).

\textbf{Pairing.} Resampling the same probes for all models narrows the interval of the pooled difference by a factor of only $1.03$, so the probe error is nearly independent between models.

\textbf{SmolLM3 against the mean of the other three.} For this ratio we use the same 2{,}000 probe resamples for all four models. It is $2.21$ $[1.93, 2.51]$ with the capped window of Apertus and $2.26$ $[1.98, 2.57]$ with its window to 8T.

\textbf{Apertus before its cooldown.} The last segment of Apertus before the cooldown runs from 11{,}852 to 13{,}532\,B tokens. It spans the change of data at 12T and ends 186\,B into the cooldown. Its gain is already $16.2 \pm 1.5$ times the gain of the capped first stage, and the three segments inside the cooldown give $21.0 \pm 6.5$, $12.3 \pm 6.7$ and $19.0 \pm 6.9$. These errors assume one floor per checkpoint, which is conservative for Apertus. Even if the cooldown acted without any delay, the part of that segment before the onset would have a gain of $11.2 \pm 2.2$ times that of the first stage, or $15.0 \pm 1.6$ if the cooldown is taken to begin at the 13.5T of the report. That part alone lowers the loss by $40\%$ of what the whole first stage did, or by $59\%$. The local gain at the end of the capped window shows the same pattern. Fitted inside the window it is $0.0111$ bpb per doubling, whereas fitted over neighboring checkpoints that reach past the doubling of the batch and the change of data, it is $0.0318$. In SmolLM2-1.7B and SmolLM3 the last stages before the decay show no resolved gain (Appendix~\ref{app:slopes}). For Apertus we therefore cannot separate the factor of the decay phase from the data stages that precede it.

\section{Domains}\label{app:domains}
Kendall's $W$ across the seven fp32 sizes of the deduplicated ladder is $0.82$ in the plateau window (steps 11{,}000 to 38{,}000), $0.34$ in the late window and $0.13$ in the tail window. The tail window is the final 8\% of training, and we exclude it from every statement, because it contains a uniform sign inversion between neighboring sizes. In this window the 160M model gains in 10 of 10 domains while the 410M model loses in 10 of 10. We have not established the cause of this inversion. An effect of the step grid is one candidate, and we therefore draw no conclusion from the tail window. Each probe also carries an epistemic-axis label that we fixed before we scored any model (80 nomothetic, 80 mixed, 40 idiographic, after \citealp{windelband1980history,allport1937personality,biber1988variation}). The median gains of nomothetic and idiographic probes are $0.0300$ and $0.0366$ bpb per doubling in the plateau window ($p = 0.099$), $0.0178$ and $0.0226$ in the late window ($p = 0.053$), and $0.0059$ and $0.0121$ in the tail window ($p = 0.299$). This comparison includes Pythia-12B, with its fp32 scores.
\begin{figure}[h]
\centering
\includegraphics[width=\textwidth]{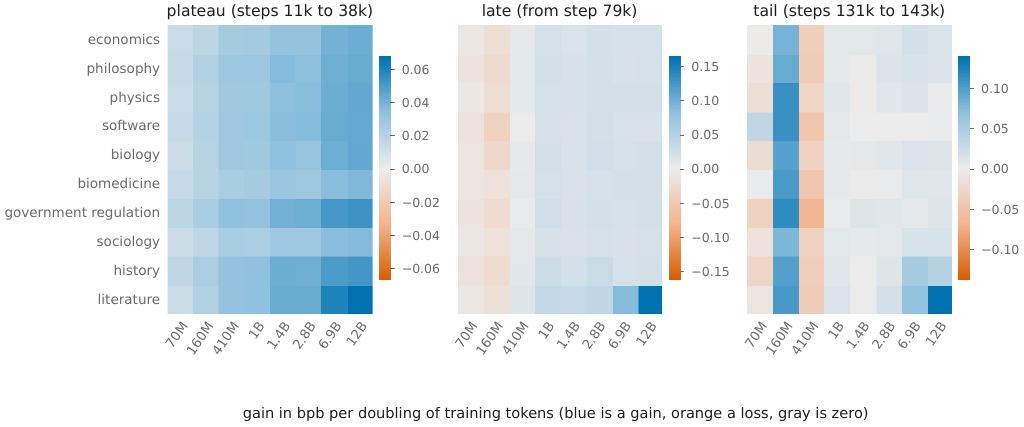}
\caption{Gain per domain across the deduplicated ladder, in three windows. Blue is a gain and orange a loss, on a separate color scale for each window. The 12B column shows the fp32 scores. We give the tables in the supplementary material.}
\label{fig:domains}
\end{figure}
\begin{figure}[h]
\centering
\includegraphics[width=\textwidth]{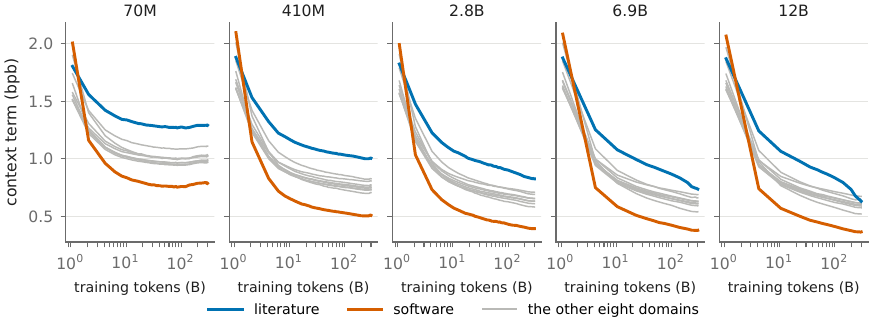}
\caption{The context term by domain over training, for five sizes of the deduplicated ladder. We draw software and literature against the other eight domains (gray). At the last checkpoint software is the lowest curve at all five sizes, and literature is the highest at the four smaller sizes, whereas at 12B sociology and history end above it.}
\label{fig:domtraj}
\end{figure}

\section{Stopping diagnostic}\label{app:stopping}
In Table~\ref{tab:stopping} we list 22 series, namely the 27 series without the five standard-Pile twins of deduplicated models, which share their checkpoint grids. The statuses are those of \S\ref{sec:further}: a run is improving above two floors, at floor within two floors of zero, and degrading below minus two. $D^{*}_{\mathrm{read}}$ is the first checkpoint after one doubling at which the gain is within two floors of zero.

\begin{table}[!tp]
\caption{The stopping diagnostic for every series. The columns give the status, the gain at the end of the run in units of the model's own noise floor, the training multiple at the end, and $D^{*}_{\mathrm{read}}$ where it is reached. $^{w}$ marks a model that we evaluate inside its constant window, and $^{\dagger}$ is explained in the text. We evaluate Pythia-12B on its fp32 scores. For SmolLM2-135M and SmolLM2-360M the end is the last checkpoint before the decay of the learning rate.}
\label{tab:stopping}
\begin{center}\small \begin{tabular}{@{}llrrl@{}}
\toprule
model & status & gain/floor & end $\times$Chin & $D^{*}_{\mathrm{read}}$ \\ \midrule
pythia-14m & improving & $+11.5$ & 1071.0$\times$ & -- \\
pythia-31m & improving & $+4.6$ & 483.7$\times$ & 84\,B (135$\times$) \\
pythia-70m-deduped & degrading & $-6.3$ & 214.2$\times$ & 73\,B (52$\times$) \\
smollm2-135m & improving & $+16.0$ & 555.7$\times$ & -- \\
pythia-160m-deduped & degrading & $-11.0$ & 92.6$\times$ & -- \\
smollm2-360m & improving & $+16.6$ & 414.4$\times$ & 2250\,B (311$\times$) \\
pythia-410m-deduped & improving & $+3.0$ & 36.6$\times$ & -- \\
bloom-560m & at floor & $+0.3$ & 18.7$\times$ & 105\,B (9$\times$) \\
pythia-1b-deduped & improving & $+15.6$ & 15.0$\times$ & -- \\
bloom-1b1 & at floor & $+0.6$ & 14.8$\times$ & 52\,B (2$\times$) \\
olmo-1b-0724 & improving & $+19.0$ & 129.2$\times$ & -- \\
pythia-1.4b-deduped & improving & $+11.4$ & 10.7$\times$ & 71\,B (3$\times$)$^{\dagger}$ \\
olmo2-1b & improving & $+18.6$ & 135.2$\times$ & -- \\
smollm2-1.7b$^{w}$ & improving & $+4.3$ & 172.6$\times$ & -- \\
bloom-1b7 & improving & $+2.6$ & 9.1$\times$ & -- \\
pythia-2.8b-deduped & improving & $+14.3$ & 5.4$\times$ & -- \\
bloom-3b & improving & $+2.3$ & 5.2$\times$ & -- \\
smollm3-3b$^{w}$ & improving & $+4.8$ & 131.8$\times$ & -- \\
amber-6.7b & improving & $+22.7$ & 9.4$\times$ & -- \\
pythia-6.9b-deduped & improving & $+8.2$ & 2.2$\times$ & -- \\
apertus-8b$^{w}$ & improving & $+3.7$ & 37.4$\times$ & -- \\
pythia-12b-deduped & improving & $+10.5$ & 1.3$\times$ & -- \\
\bottomrule
\end{tabular} \end{center}
\end{table}

\begin{figure}[!tp]
\centering
\includegraphics[width=0.94\textwidth]{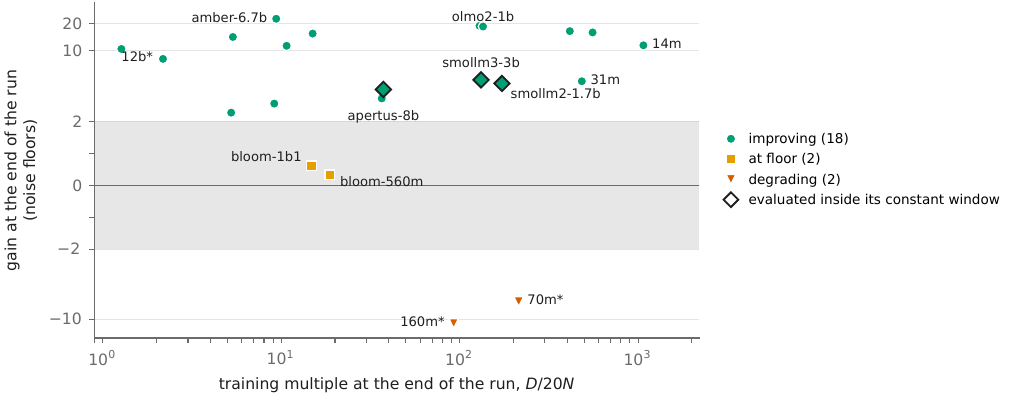}
\caption{The gain at the end of the run in units of each model's own noise floor, against the training multiple $D/20N$. The gray band is $\pm 2$ floors. Red points are the 70M and 160M runs on the deduplicated Pile, and orange points are the two BLOOM models whose floors are unusable. Models at $484\times$ to $1071\times$ still improve. We evaluate the three models with a constant window (diamonds) inside their windows.}
\label{fig:stopping}
\end{figure}

$^{\dagger}$The $D^{*}_{\mathrm{read}}$ of Pythia-1.4B on the deduplicated Pile is created by the checkpoint \texttt{step26000}, which carries the weights of the final model (Appendix~\ref{app:pool}). Without that checkpoint $D^{*}_{\mathrm{read}}$ is not reached, and the status at the end of the run is unchanged.

We judge the three models with a constant window ($^{w}$) at the last checkpoint of that window, with the local gain fitted inside the window only. The last one to five checkpoints of a window share one local window, so the value at the end is the last local gain of the window. If we allow the local window to reach across the next stage boundary, the value at the end changes. It becomes $4.0$ floors for SmolLM2-1.7B, $-0.4$ for SmolLM3, whose second stage improves more slowly, and $10.7$ for Apertus, whose next stage improves faster (Appendix~\ref{app:harvest}). For SmolLM2-135M and SmolLM2-360M the diagnostic ends at the last checkpoint with a constant learning rate, at $556\times$ and $414\times$, although their runs go on through the decay to $741\times$ and $552\times$ (Figure~\ref{fig:coverage}).

BLOOM's curves have six or seven checkpoints and give no usable floor (\S\ref{sec:setup}), so its two labels at floor reflect the quality of the floor and not a saturation of the models.

\section{Reference size and the unconditional term}\label{app:refsize}

\textbf{The first reference.} The 12 documents of $\bar q_B$ are two biomedical articles, two Python source files from one library, two literary texts, four encyclopedia articles and two regulatory notices.

\textbf{Nested references.} We take 800 documents from the validation split of the Pile and use nested subsets of 12, 50 and 200 of them, and all 800, as four references. For each reference and each checkpoint, we compute the unconditional distribution $\bar q$ as the average of the model's next-token predictions over the contexts of the reference documents, exactly as for $\bar q_B$ (\S\ref{sec:setup}). The probes and the context term are unchanged. A token is uncovered by a reference if it never occurs in the reference documents.

\textbf{The three constant windows.} In Table~\ref{tab:refsize} we give, for every reference, the uncovered share of the evaluated tokens and the slope of the unconditional term as a percentage of the loss fall. The slope is proportional to the uncovered share. In the bottom rows we give the fit of a straight line through the four nested references and its intercept at zero uncovered share, as a fraction of the loss slope. The 12 documents of $\bar q_B$ are a different sample, so we exclude them from the fit and show them for comparison only.

\begin{table}[h]
\caption{Reference size in the three constant windows. The column ``uncov.''\ is the share of the evaluated tokens that the reference does not contain. The column ``slope'' is the slope of the unconditional term as a percentage of the loss fall, per doubling of training tokens over the whole window.}
\label{tab:refsize}
\begin{center}\small \begin{tabular}{@{}lrrrrrr@{}}
\toprule
 & \multicolumn{2}{c}{SmolLM2-1.7B} & \multicolumn{2}{c}{SmolLM3-3B} & \multicolumn{2}{c}{Apertus-8B} \\
reference & uncov.\ & slope & uncov.\ & slope & uncov.\ & slope \\ \midrule
12 documents & 33.3\% & 16.4\% & 37.4\% & 32.0\% & 35.2\% & 21.5\% \\
50 documents & 18.4\% & 9.4\% & 20.2\% & 14.9\% & 19.4\% & 11.3\% \\
200 documents & 7.3\% & 2.9\% & 8.0\% & 5.9\% & 7.8\% & 4.6\% \\
800 documents & 1.9\% & 0.6\% & 2.1\% & 2.8\% & 2.0\% & 2.2\% \\
\midrule
$\bar q_B$ (12 documents) & 26.6\% & 17.2\% & 28.7\% & 22.7\% & 27.5\% & 26.0\% \\
\midrule
$r^2$ of the line & \multicolumn{2}{c}{0.998} & \multicolumn{2}{c}{0.989} & \multicolumn{2}{c}{0.996} \\
intercept\,/\,loss slope & \multicolumn{2}{c}{$-0.4\%$} & \multicolumn{2}{c}{$-0.3\%$} & \multicolumn{2}{c}{$+0.4\%$} \\
\bottomrule
\end{tabular} \end{center}
\end{table}

\textbf{Fifteen runs against 800 documents.} In Table~\ref{tab:fifteen} we repeat the measurement against the 800-document reference for twelve Pythia runs (the checkpoints after warm-up) and for the three constant windows. We split the slope of the unconditional term into the part carried by uncovered tokens and the part carried by covered tokens. The magnitude of the total is under 3\% of the loss slope in 13 of 15 runs, and the part carried by uncovered tokens is at most $1.6\%$ in every run. In the two 70M runs, a remainder of $5.2\%$ and $7.3\%$ resides in tokens that the reference does cover, and we report this remainder without being able to explain it.

\begin{table}[h]
\caption{The unconditional term against 800 documents in fifteen runs. We give its slope as a percentage of the loss slope, where a positive value means that the term rises while the loss falls. In the last two columns we split it into the parts carried by uncovered and by covered tokens.}
\label{tab:fifteen}
\begin{center}\small \begin{tabular}{@{}lrrrr@{}}
\toprule
run & uncovered share & slope\,/\,loss slope & uncovered part & covered part \\ \midrule
pythia-1.4b & 1.4\% & $+1.0\%$ & $+0.9\%$ & $+0.1\%$ \\
pythia-1.4b-deduped & 1.4\% & $+1.1\%$ & $+0.8\%$ & $+0.3\%$ \\
pythia-14m & 1.4\% & $-0.1\%$ & $+0.4\%$ & $-0.4\%$ \\
pythia-160m & 1.4\% & $+0.7\%$ & $+0.5\%$ & $+0.2\%$ \\
pythia-160m-deduped & 1.4\% & $+0.5\%$ & $+0.6\%$ & $-0.1\%$ \\
pythia-1b & 1.4\% & $+1.2\%$ & $+0.8\%$ & $+0.4\%$ \\
pythia-1b-deduped & 1.4\% & $+0.9\%$ & $+0.8\%$ & $+0.1\%$ \\
pythia-31m & 1.4\% & $-1.4\%$ & $+0.5\%$ & $-1.9\%$ \\
pythia-410m & 1.4\% & $+0.2\%$ & $+0.7\%$ & $-0.5\%$ \\
pythia-410m-deduped & 1.4\% & $+0.9\%$ & $+0.8\%$ & $+0.1\%$ \\
pythia-70m & 1.4\% & $+6.3\%$ & $+1.1\%$ & $+5.2\%$ \\
pythia-70m-deduped & 1.4\% & $+8.5\%$ & $+1.2\%$ & $+7.3\%$ \\
apertus-8b & 2.0\% & $+2.2\%$ & $+1.1\%$ & $+1.1\%$ \\
smollm2-1.7b & 1.9\% & $+0.6\%$ & $+0.9\%$ & $-0.3\%$ \\
smollm3-3b & 2.1\% & $+2.8\%$ & $+1.6\%$ & $+1.2\%$ \\
\bottomrule
\end{tabular} \end{center}
\end{table}

\textbf{What moves when the reference is small.} Tokens that never occur in the reference lose probability under $\bar q$ during training, because their averaged probability is only what the model leaks to them in contexts where they do not occur, and the leak shrinks as predictions sharpen. Tokens that the reference contains gain slightly. The entropy of $\bar q$ stays nearly constant, because it is weighted by $\bar q$ itself and therefore by frequent tokens, and those are calibrated. For tokens that the 800-document reference contains more than 300 times, the averaged surprisal matches the surprisal of their frequency in the reference to within $0.014$ bits at every checkpoint of the three windows.

\textbf{The split by token frequency.} In Table~\ref{tab:bins} of \S\ref{sec:duration} we split the slope of the unconditional term against the 800-document reference by the number of times a token occurs in that reference. The tokens that the reference lacks rise, and this rise is resolved in all three windows. Tokens that occur one to three times rise as well, although this rise is resolved in one window only. No group of more frequent tokens has a resolved slope.

\section{The two terms across training}\label{app:terms}

\textbf{The first thousand steps.} In Table~\ref{tab:warmup} we give, for twelve Pythia runs, the share of the fall in held-out loss between step 0 and step 1000 that the unconditional term supplies. We measure it against 800 documents, with a bootstrap interval over probes, and in the last column we give the same share against $\bar q_B$. For one run the available early checkpoint is step 512. The share is 40 to 42\% from 70M parameters on and larger in the two smallest models, and the run measured to step 512 gives 51\%. Because step 0 is the untrained model, a part of this fall is the step from a uniform guess to the frequencies of the tokens. Over the warm-up checkpoints after step 0 (four checkpoints, steps 64 to 1000), the share has point values of $14\text{ to }51\%$ in the eleven runs that have such a window. It is $51\%$ at 14M, $40\%$ at 31M, $21\text{ to }25\%$ from 70M to 410M and $14\text{ to }16\%$ at 1B and 1.4B. With four checkpoints the slope of the unconditional term is resolved in none of these runs, so we offer these values as a description and not as a result.

\begin{table}[h]
\caption{Share of the fall in loss that the unconditional term supplies from step 0 to the step given, in twelve Pythia runs.}
\label{tab:warmup}
\begin{center}\small \begin{tabular}{@{}lrll@{}}
\toprule
run & to step & share of the loss fall [95\% CI] & against $\bar q_B$ \\ \midrule
pythia-14m & 1000 & 53.6\% [52.9, 54.2] & 56.3\% \\
pythia-31m & 1000 & 48.4\% [47.6, 49.1] & 51.2\% \\
pythia-70m & 1000 & 42.3\% [41.4, 43.1] & 44.6\% \\
pythia-70m-deduped & 1000 & 41.8\% [40.9, 42.7] & 44.1\% \\
pythia-160m & 1000 & 41.9\% [41.1, 42.8] & 44.4\% \\
pythia-160m-deduped & 1000 & 41.7\% [40.8, 42.5] & 44.1\% \\
pythia-410m & 1000 & 42.1\% [41.2, 42.9] & 44.6\% \\
pythia-410m-deduped & 1000 & 42.3\% [41.4, 43.2] & 44.7\% \\
pythia-1b & 1000 & 40.7\% [39.8, 41.5] & 42.5\% \\
pythia-1b-deduped & 1000 & 40.1\% [39.2, 40.8] & 42.1\% \\
pythia-1.4b & 512 & 51.3\% [50.5, 52.0] & 54.1\% \\
pythia-1.4b-deduped & 1000 & 40.1\% [39.2, 40.9] & 42.3\% \\
\bottomrule
\end{tabular} \end{center}
\end{table}

\textbf{Older against newer articles.} We give the table of the contrast by term in Appendix~\ref{app:band}. The gap in the unconditional term is present at step 1000 with $92\text{ to }114\%$ of its final size in every run, and a control with no model reproduces it. For this control we count tokens in 1{,}600 held-out documents of the Pile, with the Pythia tokenizer, and compute the surprisal of every token of the articles under the counted frequencies. The newer articles exceed the older ones by $0.66$ $[0.38, 0.94]$ bits per token. Twelve variants of the count give $0.65\text{ to }0.71$, each resolved. The variants use two samples of 800 documents and their union, and either covered tokens only or additive smoothing with three constants. Per byte the count control is not resolved, and neither is the loss gap at any single model size. The decline of the loss gap with size, by contrast, is resolved per byte as well ($0.010\;[0.003, 0.017]$ bpb per doubling of parameters).

\section{The size effect in detail}\label{app:windows}

\textbf{Gain per size.} In Table~\ref{tab:gains} we list the gain of every model of the four ladders over the whole evaluated range. This is the quantity that the whole-range $\beta$ of Table~\ref{tab:ladders} regresses on $\log_2 N$. On three ladders it rises at every step in size, whereas on the standard Pythia ladder the 70M and 160M models gain less than the 14M and 31M models.

\begin{table}[h]
\caption{Gain per doubling of training tokens over the whole evaluated range, in bpb, for every model of the four ladders.}
\label{tab:gains}
\begin{center}\footnotesize \begin{tabular}{@{}lp{0.70\textwidth}@{}}
\toprule
ladder & parameters and gain per doubling over the whole range (bpb) \\ \midrule
Pythia, deduplicated & 70M $-0.0034$, 162M $+0.0058$, 410M $+0.0207$, 1B $+0.0257$, 1.4B $+0.0263$, 2.8B $+0.0302$, 6.9B $+0.0377$ \\
Pythia, standard & 14M $+0.0174$, 31M $+0.0146$, 70M $+0.0032$, 162M $+0.0099$, 410M $+0.0239$, 1B $+0.0269$ \\
SmolLM2, stable phase & 135M $+0.0059$, 362M $+0.0085$, 1.71B $+0.0138$ \\
BLOOM, ROOTS & 560M $+0.0093$, 1.065B $+0.0163$, 1.722B $+0.0227$, 3.003B $+0.0254$ \\
\bottomrule
\end{tabular} \end{center}
\end{table}

\textbf{Disjoint blocks.} We cut the evaluated range of each ladder into consecutive blocks of at least 4 checkpoints and 0.8 doublings that share no checkpoint, and we compute $\beta$ in each block (Table~\ref{tab:blocks}). It is positive and resolved in all eight blocks.

\begin{table}[h]
\caption{The size effect $\beta$ on consecutive disjoint blocks of checkpoints, with a 95\% interval from a bootstrap over probes and checkpoints.}
\label{tab:blocks}
\begin{center}\small \begin{tabular}{@{}lrrl@{}}
\toprule
ladder & tokens (B) & checkpoints & $\beta$ [95\% CI, probes and checkpoints] \\ \midrule
Pythia, deduplicated & 23.1 to 60.8 & 4 & $+0.0041\;[0.0037, 0.0044]$ \\
Pythia, deduplicated & 73.4 to 299.9 & 9 & $+0.0075\;[0.0068, 0.0089]$ \\
Pythia, standard & 16.8 to 29.4 & 5 & $+0.0018\;[0.0012, 0.0024]$ \\
Pythia, standard & 31.5 to 60.8 & 8 & $+0.0015\;[0.0012, 0.0021]$ \\
Pythia, standard & 67.1 to 119.5 & 7 & $+0.0023\;[0.0008, 0.0029]$ \\
Pythia, standard & 140.5 to 299.9 & 11 & $+0.0011\;[0.0004, 0.0013]$ \\
SmolLM2, stable phase & 250.1 to 1500.5 & 6 & $+0.0022\;[0.0015, 0.0027]$ \\
BLOOM, ROOTS & 52.4 to 209.7 & 4 & $+0.0069\;[0.0051, 0.0093]$ \\
\bottomrule
\end{tabular} \end{center}
\end{table}

\textbf{Windows.} A local gain at a checkpoint is a slope over the smallest symmetric window that has at least 4 checkpoints and 0.8 doublings, so comparisons at neighboring token counts share checkpoints. The 58 comparisons use 42 distinct windows. The largest set of windows that share no checkpoint has 8 members, and the comparisons at these 8 windows are all positive and resolved. BLOOM's four models have their own checkpoint grids, so we compare them on an interpolated grid. Each has three or four checkpoints in the evaluated range, and seven of the eight comparisons rest on windows that begin before the warm-up guard. The eighth gives nearly the same value as the whole-range estimate.

\textbf{The two Pythia corpora on the sizes they share.} The two Pythia ladders of Table~\ref{tab:ladders} cover different sizes, so their values do not compare the corpora. In Table~\ref{tab:shared} we repeat the measurement on the four sizes that both corpora have, on the same 31 checkpoints (16.8 to 300\,B tokens). We resample the same probes and the same checkpoints for both corpora, so that the difference has a paired interval. The size effect is $+0.0066$ $[0.0061, 0.0073]$ on the standard Pile and $+0.0073$ $[0.0066, 0.0082]$ on the deduplicated Pile. The ratio is $1.10$ $[1.06, 1.14]$ and the difference is $+0.0007$ $[0.0004, 0.0010]$. On the standard Pile the four-size value is 3.3 times the six-size value of Table~\ref{tab:ladders}, which shows how much the 14M and 31M models flatten that ladder. Locally the size effect is positive and resolved at 31 of 31 token counts on each corpus. In point values the deduplicated run gains less than the standard run at every size. The shortfall is largest at 70M and is resolved at 70M, 410M and 1B. When we cut the range into four disjoint blocks, the difference between the corpora is not resolved in any block, although its point value is largest in the last block, which contains the second pass over the deduplicated data. Of the five predictions that we recorded before we ran this comparison, four held. The one that failed expected the difference to be resolved in the last block.

\begin{table}[h]
\caption{The two Pythia corpora on the four sizes they share, over the same 31 checkpoints. Gains are in bpb per doubling of training tokens. The size effect has a 95\% interval from a bootstrap over probes and checkpoints, paired between the corpora. The last row is the deduplicated Pile minus the standard Pile, and an asterisk marks a difference whose 95\% interval excludes zero.}
\label{tab:shared}
\begin{center}\small \setlength{\tabcolsep}{3.5pt}
\begin{tabular}{@{}lrrrrl@{}}
\toprule
 & \multicolumn{4}{c}{gain over the whole range (bpb per doubling)} & \\
corpus & 70M & 160M & 410M & 1B & size effect $\beta$ [95\% CI] \\ \midrule
standard Pile & $+0.0032$ & $+0.0099$ & $+0.0239$ & $+0.0269$ & $+0.0066\;[0.0061, 0.0073]$ \\
deduplicated Pile & $-0.0005$ & $+0.0090$ & $+0.0220$ & $+0.0264$ & $+0.0073\;[0.0066, 0.0082]$ \\
\midrule
difference & $-0.0037$$^{*}$ & $-0.0010$ & $-0.0019$$^{*}$ & $-0.0005$$^{*}$ & $+0.0007\;[+0.0004, +0.0010]$ \\
\bottomrule
\end{tabular} \end{center}
\end{table}

\section{Context range (exploratory)}\label{app:range}

This analysis is exploratory, and no claim of the paper rests on it. For five runs we scored the probes again with the context of every token cut to its last $k$ tokens, for $k$ from 2 to 256, at the checkpoints of each run's window. In Table~\ref{tab:range} we give the slope of the loss with $k$ tokens of context as a percentage of the slope with the full context. With 256 tokens the late improvement is reproduced to $97\text{ to }103\%$ in all five runs. In the three Pythia runs 32 tokens suffice ($100\text{ to }101\%$), whereas 32 tokens reproduce $99\%$ for SmolLM3-3B and $79\%$ for SmolLM2-1.7B.

\begin{table}[h]
\caption{Slope of held-out loss with the context cut to the last $k$ tokens, as a percentage of the slope with the full context. The slope is the loss fall over each run's window.}
\label{tab:range}
\begin{center}\small \begin{tabular}{@{}lrrrrrrr@{}}
\toprule
run & $k=2$ & $k=4$ & $k=8$ & $k=16$ & $k=32$ & $k=64$ & $k=256$ \\ \midrule
smollm2-1.7b & $-$15\% & $-$3\% & 28\% & 70\% & 79\% & 85\% & 97\% \\
pythia-70m-deduped & 34\% & 61\% & 74\% & 93\% & 100\% & 104\% & 103\% \\
pythia-160m-deduped & 46\% & 60\% & 75\% & 91\% & 100\% & 102\% & 101\% \\
pythia-410m-deduped & 46\% & 59\% & 78\% & 94\% & 101\% & 102\% & 101\% \\
smollm3-3b & 18\% & 32\% & 64\% & 91\% & 99\% & 102\% & 99\% \\
\bottomrule
\end{tabular} \end{center}
\end{table}

At the last checkpoint, the context beyond the last 64 tokens is worth $0.45\text{ to }0.48$ bits per token, or $0.103\text{ to }0.107$ bpb, in the five runs. The intervals of the five overlap pairwise, and we make no claim about how this quantity changes over training.

\end{document}